\documentclass[10pt,twocolumn,letterpaper]{article}

\usepackage[pagenumbers]{cvpr} 

\usepackage{kotex}
\usepackage{cuted}
\usepackage{xcolor}
\usepackage{amsmath,amssymb}
\usepackage{algorithm}
\usepackage{algpseudocode}
\usepackage[T1]{fontenc}
\usepackage[nosfdefault]{comicneue}
\usepackage{booktabs}
\usepackage{tabularx}
\usepackage{multirow}
\usepackage[skins]{tcolorbox}
\usepackage{graphicx}
\usepackage{caption}
\usepackage{stfloats}
\usepackage{etoolbox}

\definecolor{myblue}{RGB}{0, 102, 204}
\definecolor{nodepurple}{RGB}{128, 0, 128}
\definecolor{edgeorange}{RGB}{230, 120, 0}
\definecolor{reviewgreen}{RGB}{0, 128, 0}

\newcommand{\ljy}[1]{\textcolor{myblue}{#1}}

\newcommand{\agentfont}[1]{{\comicneue\bfseries\fontsize{9pt}{11pt}\selectfont #1}}

\newcommand{\nodeagent}{\textcolor{nodepurple}{\agentfont{Node Agent}}}
\newcommand{\edgeagent}{\textcolor{edgeorange}{\agentfont{Edge Agent}}}
\newcommand{\reviewagent}{\textcolor{reviewgreen}{\agentfont{Review Agent}}}

\newcommand{\nodeagentplain}{{\agentfont{Node Agent}}}
\newcommand{\edgeagentplain}{{\agentfont{Edge Agent}}}
\newcommand{\reviewagentplain}{{\agentfont{Review Agent}}}

\definecolor{cvprblue}{rgb}{0.21,0.49,0.74}
\usepackage[pagebackref,breaklinks,colorlinks,allcolors=cvprblue]{hyperref}

\def\confName{CVPR}
\def\confYear{2027}

\title{
    \texorpdfstring{
        \begin{minipage}[c]{0.13\textwidth}
            \centering
            \includegraphics[width=\linewidth]{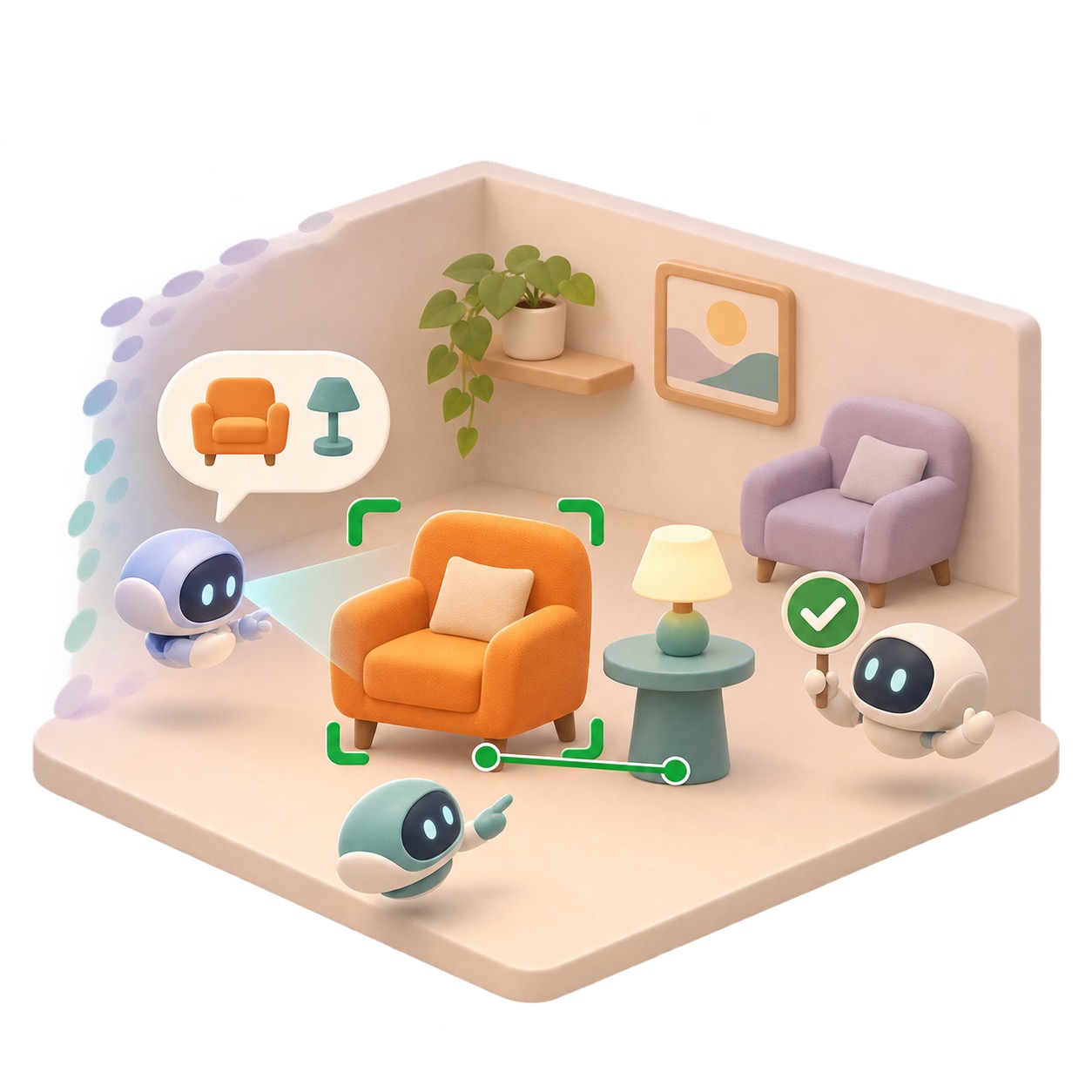}
        \end{minipage}%
        \hspace{1pt}%
        \begin{minipage}[c]{0.84\textwidth}
            \centering
            OnQue: Spatial Memory with Query-adaptive Agentic Graphs \\
            for Streaming 3D Visual Grounding
        \end{minipage}
    }{
        OnQue: Spatial Memory with Query-adaptive Agentic Graphs
        for Streaming 3D Visual Grounding
    }
}

\author{
Jaeyoon Lee\textsuperscript{*} \quad
Hojoon Jung\textsuperscript{*} \quad
Woohyeon Kim \textsuperscript{} \quad
Jihyong Oh\textsuperscript{\textdagger} \quad
Jongwon Choi\textsuperscript{\textdagger} \\
Chung-Ang University, Seoul, Korea \\
{\tt\small
\{leejaeyoon, hjjung, whkim\}@vilab.cau.ac.kr,
\{jihyongoh, choijw\}@cau.ac.kr} \\[3pt]
{\small\url{https://cau-vilab.github.io/OnQue/}}
}

\usepackage{etoc}
\AtBeginDocument{\etocdepthtag.toc{main}}

\makeatletter
\@addtoreset{ALG@line}{algorithm}
\makeatother

\begin{document}
\maketitle

\begingroup
\renewcommand{\thefootnote}{\fnsymbol{footnote}}
\footnotetext[1]{Co-first authors (equal contribution).}
\footnotetext[2]{Co-corresponding authors.}
\endgroup

\begin{strip}
    \centering
    \includegraphics[width=0.99\textwidth]{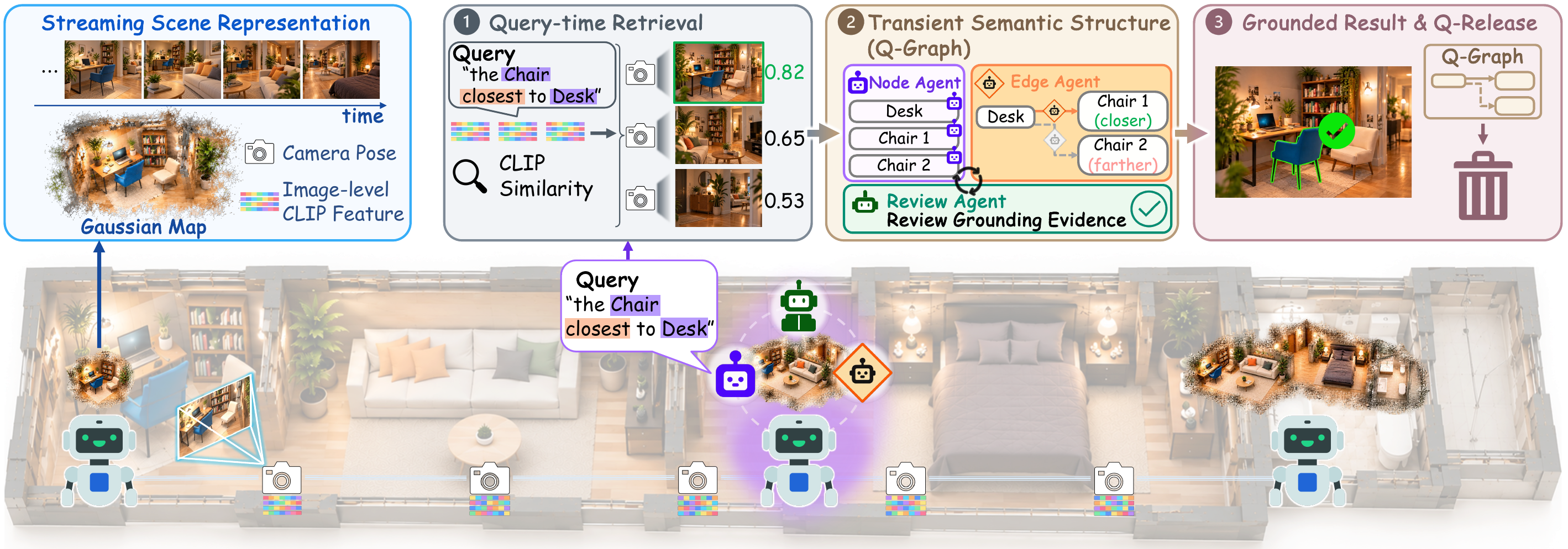}\par
    \captionsetup{hypcap=false}
    \par\vspace{-.5em}
    \captionof{figure}{
    \textbf{Spatial memory for open-vocabulary 3D visual grounding from streaming observations.}
    As an embodied agent explores, later queries may refer to previously observed objects, with object granularity and spatial relations specified at query time.
    \textbf{(1)} We retrieve query-relevant camera poses from Persistent Spatial Memory and render views from the Gaussian map at these poses.
    \textbf{(2)} We construct a transient Query-adaptive Agentic Graph (Q-Graph) to ground the required objects and parts, evaluate their spatial relations, and review the grounding evidence.
    \textbf{(3)} We return the target Gaussian regions and release the Q-Graph (Q-Release) to limit persistent storage, while retaining spatial memory for subsequent queries.
    See the project page \url{https://cau-vilab.github.io/OnQue/} for a \textit{demo video}.
    }
    \label{fig:teaser}
\end{strip}

\begin{abstract}
Open-vocabulary 3D visual grounding from streaming observations requires embodied agents to preserve visual and geometric evidence for queries about previously observed objects. 
Existing methods based on 3D Gaussian Splatting (3DGS) often precompute and store detailed semantic representations, increasing processing and storage costs as observations accumulate and risking a mismatch with the object granularity and spatial relations required by later queries.
We propose OnQue, a novel agentic memory framework for efficient grounding using 3DGS.
OnQue separates Persistent Spatial Memory (PSM) from Transient Semantic Structure (TSS), preserving scene geometry and appearance in an incrementally updated Gaussian map.
For each query, we render relevant views to construct a Query-adaptive Agentic Graph (Q-Graph) containing only the required objects, parts, and spatial relations, without retaining original RGB observations in PSM.
Within Q-Graph, the \nodeagentplain{} associates candidate objects and parts with Gaussian regions, while the \edgeagentplain{} evaluates spatial relations using visual and geometric evidence to select targets from these candidates.
The \reviewagentplain{} checks the results against the original query and guides targeted revisions.
After grounding, Q-Release discards Q-Graph while retaining PSM, improving storage efficiency by preventing query-specific semantic structures from accumulating.
Using the same Gaussian map across methods, OnQue achieves higher grounding accuracy than  streaming and offline 3DGS baselines, despite their precomputed or incrementally maintained semantic representations, while also requiring less processing time, persistent storage, and peak GPU memory usage.
\end{abstract}    
\begin{figure*}[!t]
    \centering
    \includegraphics[width=0.99\linewidth]{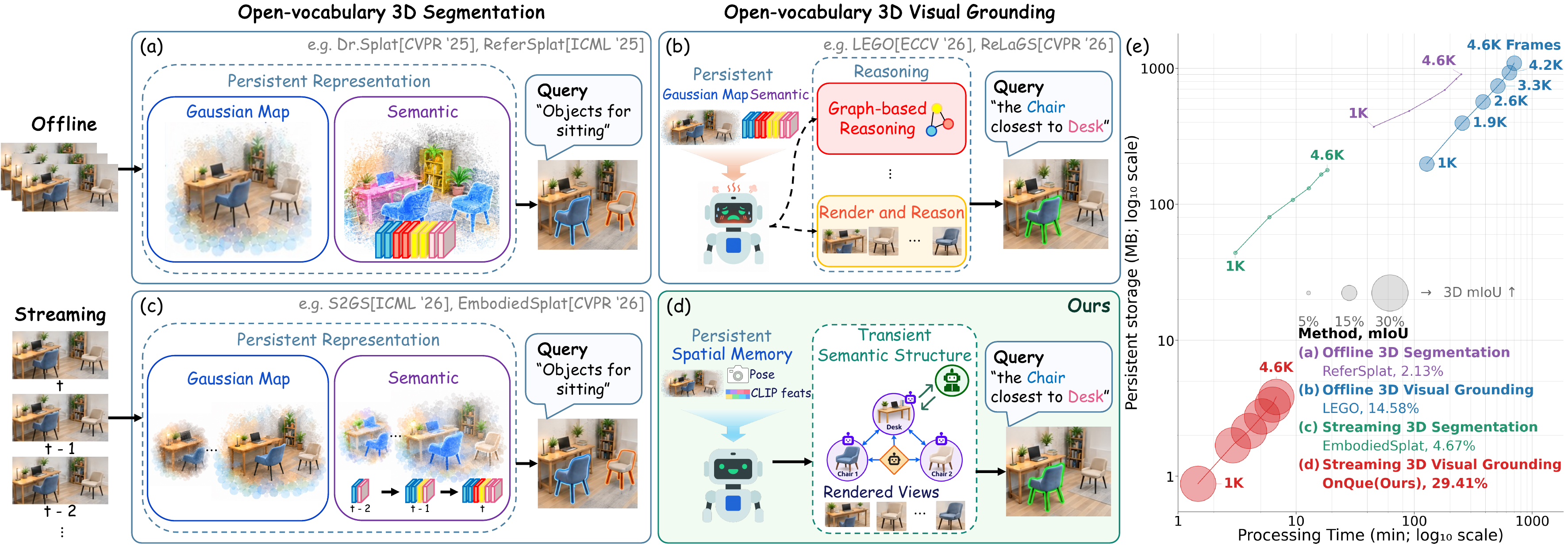}
    \par\vspace{-.5em}
    \caption{
    \textbf{Comparison of Gaussian-based 3D scene understanding paradigms.}
    \textbf{(a--c)} Representative offline segmentation, offline grounding, and streaming segmentation methods maintain persistent semantic representations alongside Gaussian maps.
    \textbf{(d)} OnQue decouples Persistent Spatial Memory from a transient Query-adaptive Agentic Graph (Q-Graph) for open-vocabulary 3D visual grounding from streaming observations.
    \textbf{(e)} On ScanRefer, all methods share the same Gaussian maps and differ only in their grounding pipelines.
    OnQue achieves the lowest processing time and persistent storage across the evaluated frame counts and the highest 3D mIoU.
    }
    \label{fig:comparison}
\vspace{-.3cm}
\end{figure*}

\section{Introduction}
\label{sec:intro}

Understanding 3D environments and following natural-language instructions are central goals for embodied agents, such as robots performing navigation and object retrieval~\cite{SplatReasoner, FOUNDIT}.
As agents explore, observations arrive sequentially from different viewpoints, and later queries may refer to previously observed objects~\cite{SplatReasoner, S2GS}.
Spatial memory in this streaming setting must therefore integrate incoming observations and preserve visual and geometric evidence for subsequent grounding (Fig.~\ref{fig:teaser}).
The  challenge is to support accurate grounding while managing processing time and persistent storage as observations accumulate.

Recent work has extended 3D Gaussian Splatting (3DGS)~\cite{3DGS} from scene representation to renderable spatial memory, preserving scene geometry and appearance for language-guided reasoning and grounding~\cite{GSMem, SplatReasoner}.
In offline settings, open-vocabulary 3D segmentation methods~\cite{LangSplat, DRSplat} associate language features with Gaussian regions for text-based retrieval and segmentation (Fig.~\ref{fig:comparison} (a)).
Offline 3D visual grounding methods use hierarchical and relational representations~\cite{LEGO, ReLaGS} or combine semantic retrieval with novel-view synthesis~\cite{SplatReasoner} to localize objects described by natural-language queries (Fig.~\ref{fig:comparison} (b)).
In streaming settings, semantic reconstruction methods~\cite{EmbodiedSplat, S2GS} incrementally update Gaussian geometry and semantics to support open-vocabulary 3D segmentation as observations arrive (Fig.~\ref{fig:comparison} (c)).
These approaches retain detailed semantic representations for reuse across queries.

However, precomputed semantic representations may represent objects too coarsely or omit spatial relations needed for later queries, even when the underlying visual and geometric evidence remains available~\cite{FOUNDIT, ReLaGS}.
For example, using the whole bear rather than its head as the spatial reference for ``the cup closest to the teddy bear's head'' can lead to incorrect target selection.
The object regions and spatial relations should therefore be checked together against the query.
Precomputation can increase both processing time and persistent storage when finer-grained object regions and additional spatial relations are encoded to support a wider range of queries.
The central question is what an embodied agent should retain across queries and how the agent should use that memory to construct and verify query-specific object and relation representations.

To address the question, we propose OnQue, an agentic memory framework for efficient open-vocabulary 3D visual grounding from streaming observations. 
OnQue maintains a renderable scene representation across queries and constructs a temporary semantic representation for each query. 
As observations arrive, an external streaming reconstruction backbone incrementally updates a 3D Gaussian map within OnQue’s Persistent Spatial Memory (PSM). 
The PSM retains the Gaussian map, camera poses, intrinsics, and image-level CLIP features without storing the original RGB observations.

For each query, OnQue renders relevant views from the Gaussian map to construct a Transient Semantic Structure (TSS). 
Within TSS, OnQue constructs a Query-adaptive Agentic Graph (Q-Graph) containing only the object, part, and relation representations required by the query.
The \nodeagentplain{} identifies candidate objects and parts and associates each candidate with a Gaussian region. 
The \edgeagentplain{} evaluates the queried spatial relations using visual and geometric evidence and selects targets from the candidates.
The \reviewagentplain{} checks the selected targets against the original query and guides revisions as needed. 
After OnQue returns the target Gaussian regions, Q-Release discards Q-Graph and retains the PSM for subsequent queries.



We evaluate our framework against streaming and offline Gaussian-based methods under causal streaming conditions.
For each query, all methods are restricted to the same observations available at query arrival and use the same Gaussian map, with identical geometry and appearance.
As shown in Fig.~\ref{fig:comparison} (e), OnQue scales efficiently with the observation stream, with time and storage savings over streaming 3DGS baselines growing as more frames arrive. 
OnQue is more efficient even than offline 3DGS baselines, with shorter processing time, less persistent storage, and lower peak GPU memory usage, while achieving higher grounding accuracy on compositional queries.


Our key contributions are as follows:
\begin{itemize}
    \item 
    We propose OnQue, an agentic memory framework for streaming open-vocabulary 3D visual grounding. OnQue renders views from an incrementally updated Gaussian map in Persistent Spatial Memory to build a Transient Semantic Structure for each query.
    \item 
    We design Q-Graph, a Query-adaptive Agentic Graph that constructs only the object and relation representations required by each query through the \nodeagentplain{} and \edgeagentplain{}.
    The \reviewagentplain{} guides targeted revisions, while Q-Release discards Q-Graph after grounding to prevent the accumulation of query-specific semantic structures.
    \item
    OnQue achieves higher grounding accuracy on compositional queries with shorter processing time, less persistent storage, and lower peak GPU memory usage than the streaming and offline Gaussian-based baselines.
\end{itemize}

\section{Related Work}
\label{sec:Related}

\subsection{Gaussian-based 3D Scene Understanding}

Grounding natural-language queries in 3D requires linking language to scene geometry and appearance~\cite{ZeroSplat,REALM}.
Prior methods associate CLIP-based features with Gaussians for object retrieval and segmentation, but feature similarity alone may not distinguish same-category objects by spatial relations~\cite{LangSplat,DRSplat,LEGaussian,OpenGaussian,FastLGS,LUDVIG}.
Referring segmentation methods use spatial cues to align language with object regions~\cite{ReferSplat,GeoCGA}.
Scene graphs encode object hierarchies and spatial relations~\cite{LEGO,ReLaGS}, while query-conditioned graph reasoning supports referring segmentation~\cite{QAGaussian}.
However, precomputed representations may not match the granularity and spatial relations required by later queries~\cite{FOUNDIT}.

Gaussian maps support embodied reasoning by rendering query-relevant views of previously observed objects, including those outside the current view~\cite{GSMem,SplatReasoner}.
Streaming reconstruction methods incrementally update Gaussian geometry and semantics~\cite{EmbodiedSplat,S2GS}, while dynamic scene graphs accommodate object additions and removals~\cite{DGSGMine}.
Constructing and maintaining detailed semantics for future queries can increase processing time and persistent storage as observations accumulate (Fig.~\ref{fig:comparison} (c)).

For open-vocabulary 3D visual grounding from streaming observations, our framework separates PSM from TSS.
We retain visual and geometric evidence across queries and use this evidence to construct and check only the object and relation representations required by each query.
After grounding, we discard the query-specific semantic structures while retaining PSM.


\subsection{Agentic Visual Reasoning and Verification}

Recent agentic approaches separate reasoning, execution, and verification into distinct roles, using feedback to guide actions
~\cite{Real-LOD,VLM-GSC,SAGE}.
In image restoration and editing, agents revise prompts and plans through feedback~\cite{HarnessIR,AgentBanana,AgenticIR}.
For 3D reconstruction and world generation, agentic frameworks use visual feedback to refine object placements and verify 2D/3D consistency~\cite{HARMONY,WorldAgents}.
In embodied navigation, agents guide search and verify candidates using observations and navigation tools feedback~\cite{SuperNav,COME-robot}.

These approaches motivate agentic feedback for streaming 3D visual grounding, where each query may require different object granularity and spatial relations.
OnQue uses agentic reasoning to construct and verify query-specific object and relation representations from PSM, with feedback guiding additional evidence acquisition and targeted revisions.
These representations remain transient, limiting persistent semantic storage across queries.

\begin{figure*}[!t]
    \centering
    \includegraphics[width=0.99\linewidth]{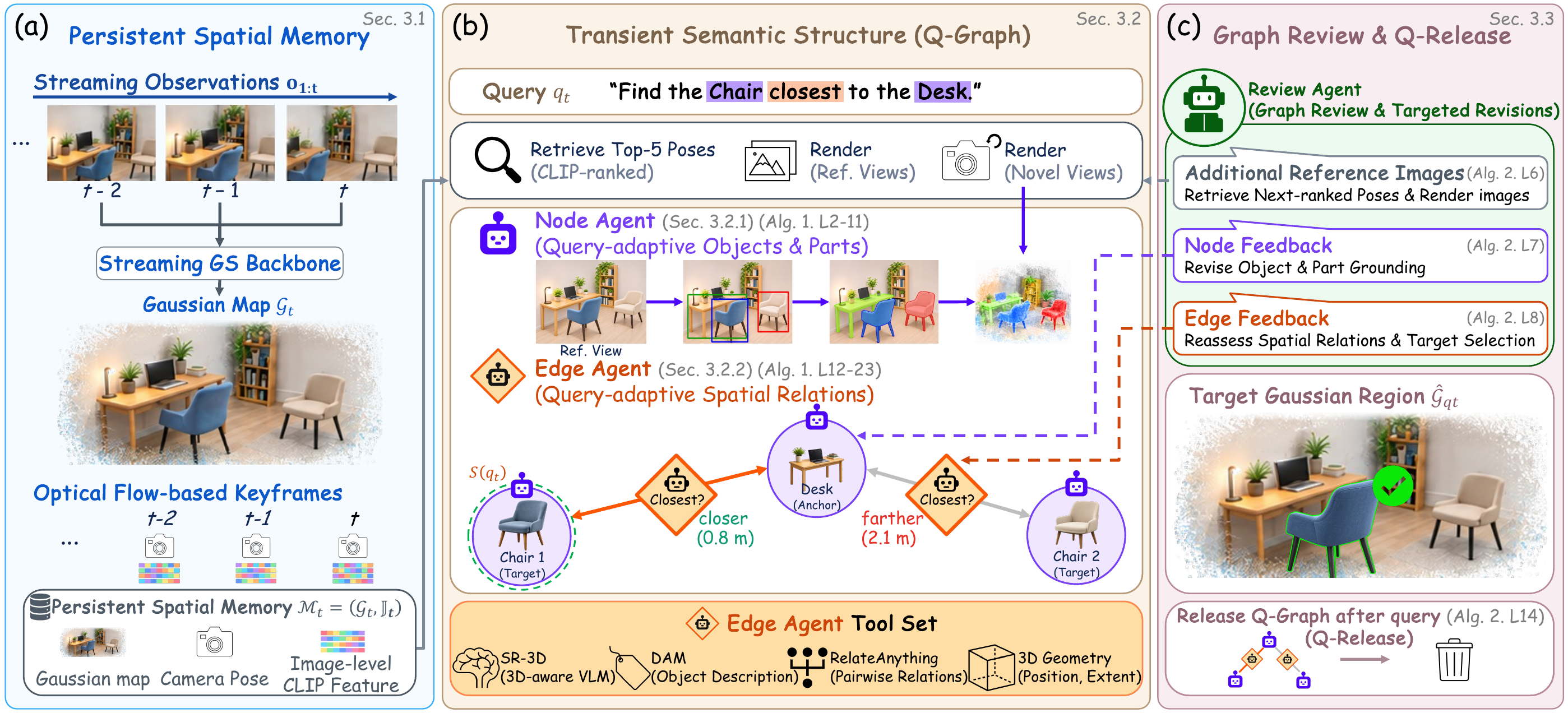}
    \par\vspace{-.5em}
    \caption{
    \textbf{Overview of our framework.}
    \textbf{(a)} Streaming observations incrementally update a Gaussian map. For selected keyframes, we retain camera poses, intrinsics, and image-level CLIP features rather than the original RGB observations, supporting on-demand rendering and query-conditioned retrieval (Sec.~\ref{sec:persistent_memory}).
    \textbf{(b)} For each query, we construct a transient Query-adaptive Agentic Graph (Q-Graph; Sec.~\ref{sec:Q-Graph}): the \nodeagent{} (Sec.~\ref{sec:Node_Agent}) grounds objects and parts as Gaussian regions, and the \edgeagent{} (Sec.~\ref{sec:Edge_Agent}) evaluates spatial relations using visual and geometric evidence.
    \textbf{(c)} The \reviewagent{} (Sec.~\ref{sec:Review_Agent}) requests additional rendered reference views and provides targeted feedback to refine object and part grounding, reassess spatial relations, and revise target selection.
    After returning the target Gaussian regions, we discard the Q-Graph (Q-Release) while retaining Persistent Spatial Memory for subsequent queries.
    }
    \label{fig:framework}
    \vspace{-.3cm}
\end{figure*}

\section{Method}
\label{sec:method}

\noindent\textbf{Problem setup.}
We consider open-vocabulary 3D visual grounding for an embodied agent receiving streaming observations $o_{1:t}$, with the required object granularity and spatial relations specified by each query.
As observations arrive, an external streaming reconstruction backbone~\cite{EmbodiedSplat} initializes and incrementally updates a Gaussian map, yielding $\mathcal{G}_t$ at time $t$.
Given a natural-language query $q_t$ at time $t$, our goal is to identify the referred objects or parts and return the union of their Gaussian regions, $\widehat{\mathcal{G}}_{q_t} \subseteq \mathcal{G}_t$.
A \emph{Gaussian region} is a subset of Gaussian primitives associated with an object or part.
Objects or parts that $q_t$ asks to locate are \emph{targets}, while those serving as spatial references for target identification are \emph{anchors}.
Our PSM is $\mathcal{M}_t = (\mathcal{G}_t, \mathbb{J}_t)$, where $\mathbb{J}_t$ associates camera poses and intrinsics with image-level CLIP features~\cite{CLIP} extracted from selected observations within $o_{1:t}$.
Each query uses only the memory accumulated up to time $t$, with $\mathcal{G}_t$ fixed during grounding.

\noindent\textbf{Overview.}
To reduce processing time and persistent storage for query-specific grounding from streaming observations, our framework separates PSM from TSS (Fig.~\ref{fig:framework} (a, b)).
When a query arrives, we retrieve query-relevant keyframe poses from $\mathbb{J}_t$ and render $\mathcal{G}_t$ at these poses (Sec.~\ref{sec:persistent_memory}).
Using the rendered views, we construct a Query-adaptive Agentic Graph (Q-Graph), in which the \nodeagent{} grounds candidate objects and parts as Gaussian regions and the \edgeagent{} checks spatial relations to select targets (Sec.~\ref{sec:Q-Graph}).
The \reviewagent{} checks the grounding results against the original query and provides feedback that guides additional-view retrieval or targeted revisions (Sec.~\ref{sec:Review_Agent}).
After returning the target Gaussian regions, we apply Q-Release, a post-query policy that discards Q-Graph while retaining $\mathcal{M}_t$ for subsequent queries.
\textit{Suppl.} Fig.~\ref{fig:supp_pipeline} illustrates the full pipeline step by step using a dataset example.

\subsection{Persistent Spatial Memory}
\label{sec:persistent_memory}

To reduce persistent storage, we reuse the Gaussian map for \emph{on-demand view rendering} at stored keyframe poses rather than retain the original RGB observations.
The streaming reconstruction component of EmbodiedSplat~\cite{EmbodiedSplat} updates $\mathcal{G}_t$ to preserve scene geometry and appearance.
For each keyframe, $\mathbb{J}_t$ stores its camera pose, intrinsics, and an image-level CLIP feature for retrieval (Fig.~\ref{fig:framework}(a)).

We select keyframes using the optical-flow-based policy of VGGT-SLAM 2.0~\cite{VGGTslam} to limit redundant entries in $\mathbb{J}_t$.
A new keyframe is selected when the optical-flow displacement score relative to the last selected keyframe exceeds a threshold.
We extract each keyframe's image-level CLIP feature from the original RGB observation using a pretrained CLIP image encoder~\cite{CLIP}.


To retrieve query-relevant camera poses, we rank the keyframe entries in $\mathbb{J}_t$ by cosine similarity between the CLIP text feature of $q_t$ and their stored image-level features.
We initially render $\mathcal{G}_t$ at the top-5 camera poses to obtain \emph{reference images} $\{I_v\}_{v\in\mathcal{V}}$, where $\mathcal{V}$ indexes the selected camera poses.
When the \reviewagentplain{} requests more evidence, we render $\mathcal{G}_t$ at the next unused camera poses in the same ranking (Sec.~\ref{sec:Review_Agent}).

\subsection{Transient Semantic Structure (Q-Graph)}
\label{sec:Q-Graph}

Q-Graph organizes the object and relation representations required by $q_t$ through the \nodeagentplain{} (Sec.~\ref{sec:Node_Agent}) and \edgeagentplain{} (Sec.~\ref{sec:Edge_Agent}).
Candidate records associate objects and parts with Gaussian regions and reference-image masks, while relation records retain spatial-relation assessments and supporting visual and geometric evidence.
These records support review and targeted revisions (Sec.~\ref{sec:Review_Agent}).
Alg.~\ref{alg:qgraph_construction} summarizes Q-Graph construction from the reference images obtained in Sec.~\ref{sec:persistent_memory}.

\begin{algorithm}[t]
\caption{Q-Graph construction}
\label{alg:qgraph_construction}
\footnotesize
\begin{algorithmic}[1]
\Require Query $q_t$; fixed Gaussian map $\mathcal{G}_t$;
         reference images $\{I_v\}_{v\in\mathcal{V}}$
         rendered from $\mathcal{G}_t$, with camera poses and intrinsics $\{\Pi_v\}_{v\in\mathcal{V}}$
\Ensure Q-Graph $\mathcal{Q}$; target set $S(q_t)$

\State \textbf{Init} $\mathcal{Q}$ with reference images and cameras

\Statex \nodeagent{} (Sec.~\ref{sec:Node_Agent}, Fig.~\ref{fig:framework} (b))
\State $(\mathcal{C},\{b_{cv}\})\gets
       \operatorname{\textcolor{nodepurple}{\mathit{NodeAgent}}}
       (q_t,\{I_v\}_{v\in\mathcal{V}})$
       \label{ln:qg_candidates}
\For{each box $b_{cv}$}
    \Comment{\emph{agent-guided box prompting}}
    \State $M_{cv}\gets
           \operatorname{\mathit{RunSAM3}}(I_v,b_{cv})$
           \Comment{highest predicted IoU}
\EndFor
\label{ln:qg_masks}

\For{$c\in\mathcal{C}$}
\label{ln:qg_contributions}
    \State $\mathcal{V}_c^{\mathrm{ref}}\gets
           \{v\in\mathcal{V}:b_{cv}\text{ is defined},\
           |M_{cv}|>0\}$
           \label{ln:qg_refviews}
    \State \textbf{Compute} $F_{gc}^{v},B_{gc}^{v}$
           \Comment{\textit{Suppl.} Eq.~\ref{eq:node_mask_contributions}}
    \State $\mathcal{G}_c^{\mathrm{init}}\gets
           \mathcal{H}_c(\mathcal{V}_c^{\mathrm{ref}},1)$
           \Comment{\textit{Suppl.} Eq.~\ref{eq:node_multiview_support}}
\EndFor
\label{ln:qg_initial}

\State $\{\mathcal{G}_c\}_c\gets
       \operatorname{\mathit{NVSRefine}}
       \bigl(\mathcal{G}_t,\{\mathcal{G}_c^{\mathrm{init}}\}_c,
       \{M_{cv}\},\{\Pi_v\}_{v\in\mathcal{V}}\bigr)$
       \Comment{\textit{Suppl.} Alg.~\ref{alg:node_nvs}}
       \label{ln:qg_nvs}

\Statex \edgeagent{} (Sec.~\ref{sec:Edge_Agent}, Fig.~\ref{fig:framework} (b))
\For{$v\in\mathcal{V}$}
\label{ln:qg_annotate}
    \State $\widetilde I_v\gets
           \operatorname{\mathit{Annotate}}
           \bigl(I_v,\{(M_{cv},c):
           v\in\mathcal{V}_c^{\mathrm{ref}}\}\bigr)$
\EndFor
\State $\mathcal{D}\gets
       \operatorname{\mathit{Measure}}(\{\mathcal{G}_c\}_c)$
       \label{ln:qg_measurements}
\State \textbf{Store} $\mathcal{C}$, $\{\mathcal{G}_c\}_c$,
       $\{M_{cv}\}$, $\{\widetilde I_v\}$, $\mathcal{D}$,
       and reasoning in $\mathcal{Q}$
       \label{ln:qg_evidence}

\If{only one grounded target candidate $c$ is available}
    \label{ln:qg_single}
    \State $S(q_t)\gets\{c\}$
           \label{ln:qg_forward}
\Else
    \State $(S(q_t),\mathcal{Q})\gets
           \operatorname{\textcolor{edgeorange}{\mathit{EdgeAgent}}}
           (q_t,\mathcal{Q})$
           \label{ln:qg_select}
\EndIf

\State \textbf{Store} $S(q_t)$, spatial-relation assessments,
       associated evidence in $\mathcal{Q}$
       \label{ln:qg_store}
\State \textbf{Do} $\operatorname{\mathit{MarkLinks}}(\mathcal{Q})$
       \Comment{both masks in the same image}
       \label{ln:qg_links}
\State \Return $(\mathcal{Q},S(q_t))$

\end{algorithmic}
\end{algorithm}
\setlength{\textfloatsep}{9pt}


\subsubsection{Node Agent}
\label{sec:Node_Agent}

To focus segmentation on the objects and parts required by $q_t$, we use \emph{agent-guided box prompting} (Fig.~\ref{fig:framework} (b)).
The \nodeagentplain{} jointly examines $q_t$ and the reference images to identify candidates $\mathcal{C}$, assign their target or anchor roles, and predict their bounding boxes $\{b_{cv}\}$.
It assigns the same candidate ID to boxes judged to correspond to the same object or part across images.
We use these boxes as spatial prompts for SAM3~\cite{SAM3} on the full reference images to obtain candidate masks $M_{cv}$ (Alg.~\ref{alg:qgraph_construction}. L\ref{ln:qg_candidates}--\ref{ln:qg_masks}).

We associate these 2D masks with 3D Gaussian regions by accumulating each Gaussian's rendering contributions across images of the same candidate~\cite{FlashSplat,ZeroSplat} (Alg.~\ref{alg:qgraph_construction}. L\ref{ln:qg_contributions}--\ref{ln:qg_initial}).
A view supports a Gaussian when its contribution inside the candidate's mask exceeds that outside.
We include a Gaussian in the initial region when its accumulated contribution inside the masks exceeds that outside and at least one reference image supports it.

To supplement the limited coverage of the reference images, novel-view synthesis (NVS) provides additional segmentation evidence using boxes around the projected initial regions to prompt SAM3 in novel views (Alg.~\ref{alg:qgraph_construction}. L\ref{ln:qg_nvs}).
We expand each region with existing Gaussians satisfying the same accumulated-contribution condition and supported by at least two novel views.
NVS images are used for segmentation and Gaussian-region refinement, not as direct agent inputs; the Gaussian map remains fixed.

\subsubsection{Edge Agent}
\label{sec:Edge_Agent}

The \edgeagentplain{} first interprets the spatial relations specified in $q_t$ to distinguish among target candidates.
It checks these relations using reference images $\{\widetilde I_v\}_{v\in\mathcal V}$ annotated with SAM masks and candidate IDs, together with geometric measurements $\mathcal D$ from the Gaussian regions (Alg.~\ref{alg:qgraph_construction}. L\ref{ln:qg_annotate}--\ref{ln:qg_evidence}).
$\mathcal D$ contains candidate positions, extents, and distances measured in the coordinate system of $\mathcal G_t$; the corresponding camera poses are also used for viewpoint-dependent spatial relations.
When these images and measurements are insufficient to determine whether candidates satisfy the queried spatial relations, the \edgeagentplain{} selectively calls DAM~\cite{DAM}, RelateAnything~\cite{RelateAnything}, or SR-3D~\cite{SR3D} for object descriptions or spatial-relation reasoning.

Using this visual and geometric evidence, the \edgeagentplain{} selects targets $S(q_t)$ (\ljy{Fig.~\ref{fig:framework} (b)}; Alg.~\ref{alg:qgraph_construction}. L\ref{ln:qg_select}).
When the \nodeagentplain{} provides only one target candidate, that candidate is passed directly to the \reviewagentplain{} without an initial \edgeagentplain{} call (Alg.~\ref{alg:qgraph_construction}. L\ref{ln:qg_single}--\ref{ln:qg_forward}).
Target--anchor connections are marked in reference images containing both masks (Alg.~\ref{alg:qgraph_construction}. L\ref{ln:qg_links}).
Q-Graph provides the selected targets, checked spatial relations, corresponding Gaussian regions, and visual and geometric evidence to the \reviewagentplain{}.




\begin{figure*}[!t]
    \centering
    \includegraphics[width=0.99\linewidth]{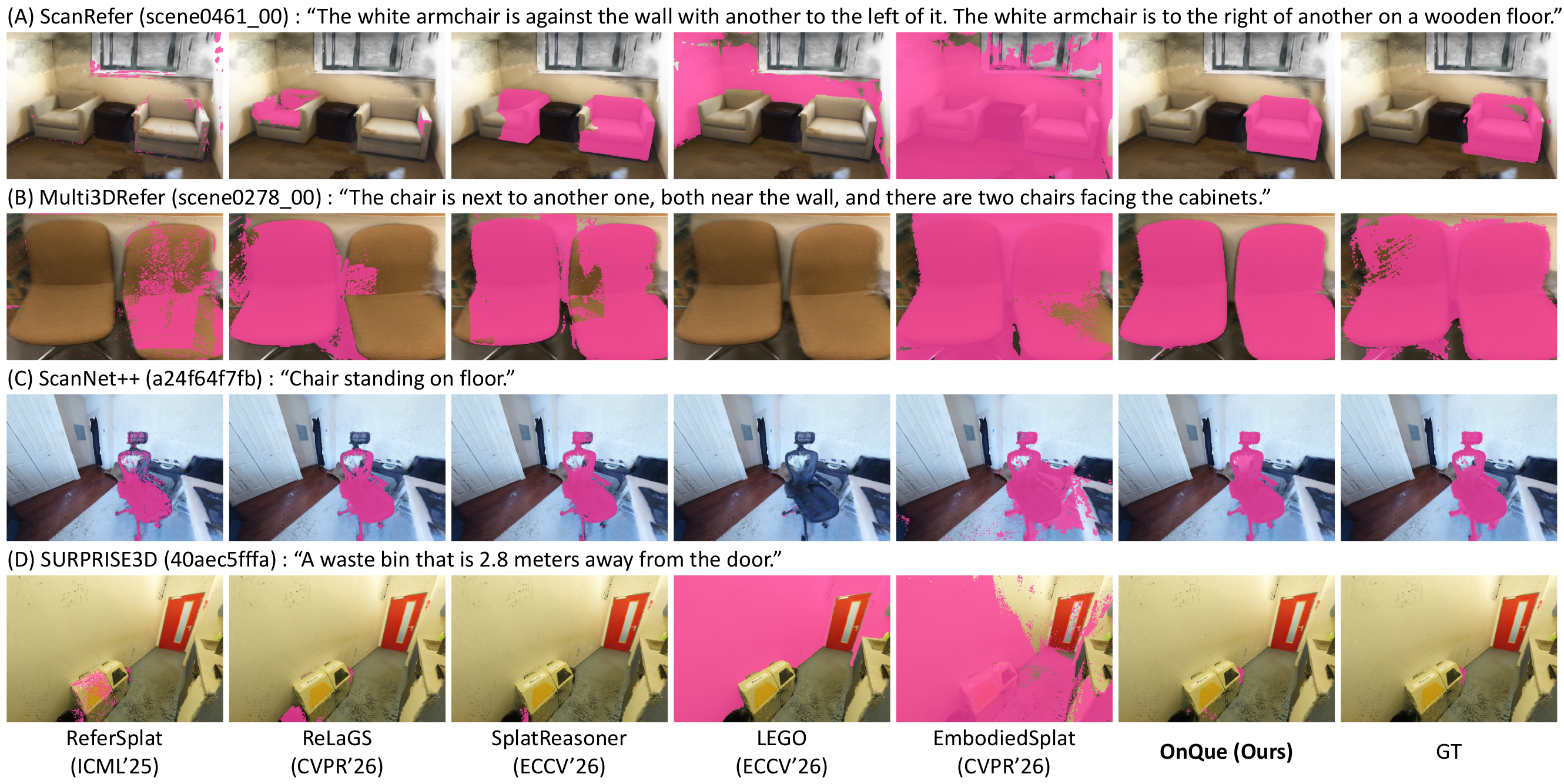}
    \par\vspace{-.5em}
    \caption{
    \textbf{Qualitative Comparison of Open-Vocabulary 3D Visual Grounding.}
    Panels A--D show selected examples from ScanRefer, Multi3DRefer, ScanNet++, and SURPRISE3D, respectively.
    For each query, predicted and GT target Gaussian regions are highlighted.
    \textbf{OnQue} predicts regions that closely match GT while limiting non-target coverage.
    See the project page \url{https://cau-vilab.github.io/OnQue/} for more examples.
    }
    \label{fig:Qualitative}
    \vspace{-.5cm}    
\end{figure*}

\begin{algorithm}[t]
\caption{Review and Q-Release}
\label{alg:review_release}
\footnotesize
\begin{algorithmic}[1]
\Require Query $q_t$; PSM
         $\mathcal{M}_t=(\mathcal{G}_t,\mathbb{J}_t)$
         at query time $t$;
         Q-Graph $\mathcal{Q}$ and proposed targets $S=S(q_t)$
         from Alg.~\ref{alg:qgraph_construction}
\Ensure Target Gaussian regions
        $\widehat{\mathcal{G}}_{q_t}\subseteq\mathcal{G}_t$;
        $\mathcal{M}_t$

\Statex \reviewagent{}
        (Sec.~\ref{sec:Review_Agent}, Fig.~\ref{fig:framework} (c))

\State $(a,\mathcal{F})\gets
       \operatorname{\textcolor{reviewgreen}{\mathit{ReviewAgent}}}
       (q_t,\mathcal{G}_t,\mathcal{Q},S)$
       \Comment{includes object-only renders}
       \label{ln:rv_inspect}

\While{$a=\mathrm{false}$}
    \Comment{Current result not approved}
    \label{ln:rv_loop}
    \State $f\gets
           \operatorname{\mathit{NextRequest}}(\mathcal{F},\mathcal{Q})$
           \Comment{evidence and attempt checks; \textit{Suppl.} Sec.~\ref{sec:supp_review_termination}}
           \label{ln:rv_request}
    \State \textbf{if} $f=\varnothing$ \textbf{then break}
           \label{ln:rv_exhausted}
    \State $(\mathcal{Q}^{+},S^{+})\gets
           \operatorname{\mathit{Copy}}(\mathcal{Q},S)$
           \label{ln:rv_copy}

    \State \textbf{if} $f.\mathrm{type}=\textsf{images}$
           \textbf{then}
           \label{ln:rv_views}
    \Statex \hspace{\algorithmicindent}\hspace{\algorithmicindent}
            $\operatorname{\mathit{Additional Reference Images}}
            (q_t,\mathcal{M}_t,\mathcal{Q}^{+},f)$
            \Comment{Sec.~\ref{sec:persistent_memory}}

    \State \textbf{if} 
       $f.\mathrm{type}=\textsf{grounding}$ or new images obtained
           \textbf{then}
           \label{ln:rv_node}
    \Statex \hspace{\algorithmicindent}\hspace{\algorithmicindent}
            $(\mathcal{Q}^{+},S^{+})\gets
            \operatorname{\mathit{\textcolor{nodepurple}{NodeFeedback}}}
            (q_t,\mathcal{G}_t,\mathcal{Q}^{+},S^{+},f)$

    \State \textbf{if} $f.\mathrm{type}=\textsf{relation}$ or relation/selection affected
           \textbf{then}
           \label{ln:rv_edge}
    \Statex \hspace{\algorithmicindent}\hspace{\algorithmicindent}
            $(\mathcal{Q}^{+},S^{+})\gets
            \operatorname{\mathit{\textcolor{edgeorange}{EdgeFeedback}}}
            (q_t,\mathcal{Q}^{+},f)$

    \State $(\mathcal{Q},S,a,\mathcal{F})\gets$
           \label{ln:rv_compare}
    \Statex \hspace{\algorithmicindent}\hspace{\algorithmicindent}
            $\operatorname{\textcolor{reviewgreen}{\mathit{CompareResults}}}
            \bigl(q_t,\mathcal{G}_t,
            (\mathcal{Q},S),(\mathcal{Q}^{+},S^{+}),f\bigr)$
\EndWhile
\label{ln:rv_loop_end}

\State $S^{\star}(q_t)\gets S$
       \label{ln:rv_final_targets}
\State $\widehat{\mathcal{G}}_{q_t}\gets
       \bigcup_{c\in S^{\star}(q_t)}\mathcal{G}_c$
       \label{ln:rv_output_set}
\State \textbf{Output} $\widehat{\mathcal{G}}_{q_t}$
       \label{ln:rv_output}
\State \textbf{Do} $\operatorname{\mathit{QRelease}}(\mathcal{Q})$
       \Comment{retain $\mathcal{M}_t$}
       \label{ln:rv_release}
\end{algorithmic}
\end{algorithm}

\subsection{Review Agent \& Q-Release}
\label{sec:Review_Agent}

The \reviewagentplain{} checks the proposed targets $S(q_t)$ and the spatial relations used for target selection against $q_t$, producing feedback $\mathcal{F}$ for evidence acquisition and targeted revisions (Fig.~\ref{fig:framework} (c); Alg.~\ref{alg:review_release}. L\ref{ln:rv_inspect}).
To inspect the acquired 3D regions, it supplements Q-Graph's visual and geometric evidence with object-only renders of the target and anchor Gaussian regions.
It compares these renders with SAM-marked reference images from the same camera poses to identify mismatches between the acquired regions and the objects and parts identified in 2D.

From $\mathcal{F}$, we select the next executable request $f$ (Alg.~\ref{alg:review_release}. L\ref{ln:rv_request}).
When visual evidence is insufficient, we render \emph{Additional Reference Images} from $\mathcal{G}_t$ at unused keyframe poses in descending CLIP-similarity order (Alg.~\ref{alg:review_release}. L\ref{ln:rv_views}).
For object or region errors, \emph{Node Feedback} specifies the error and proposes visible replacement objects or revised bounding boxes for the \nodeagentplain{} to check before applying corrections (Alg.~\ref{alg:review_release}. L\ref{ln:rv_node}).
For relation or target-selection errors, \emph{Edge Feedback} directs the \edgeagentplain{} to reassess the relevant spatial relations and target selection (Alg.~\ref{alg:review_release}. L\ref{ln:rv_edge}).
After the required follow-up operations are complete, the \reviewagentplain{} compares the revision with the currently adopted result using the visual and geometric evidence.
It adopts the revision only when this evidence indicates a better match to $q_t$; otherwise, it retains the current result (Alg.~\ref{alg:review_release}. L\ref{ln:rv_compare}).
Without additional relevant evidence or verified changes to the adopted object correspondences or roles relevant to the correction, we set the attempt limit to one per correction type for the same issue and affected object or relation.
The loop terminates when the \reviewagentplain{} approves the current result ($a=\mathrm{true}$) or no permitted request for additional evidence or correction remains ($f=\varnothing$; Alg.~\ref{alg:review_release}. L\ref{ln:rv_loop}--\ref{ln:rv_loop_end}).

We return $\widehat{\mathcal{G}}_{q_t}$, the union of the Gaussian regions associated with the final adopted target set $S^{\star}(q_t)$ (Alg.~\ref{alg:review_release}. L\ref{ln:rv_final_targets}--\ref{ln:rv_output}).
Q-Release then discards Q-Graph and its query-specific evidence while retaining PSM $\mathcal{M}_t$ for subsequent queries, preventing the accumulation of query-specific semantic structures (Alg.~\ref{alg:review_release}. L\ref{ln:rv_release}).

\begin{table*}[t]
\centering

\caption{
\textbf{Quantitative Comparison on Open-Vocabulary Datasets.}
All methods share the same Gaussian map per scene for fair comparison.
OnQue achieves the highest grounding accuracy with the lowest persistent storage, peak GPU memory usage, and processing time among the compared methods.
Persistent storage excludes the shared Gaussian map.
$^{*}$ indicates averages that include zero scores for queries in scenes with out-of-memory (OOM) failures; N/A denotes unavailable cost measurements due to OOM.
$^{\dagger}$ marks baselines using the same VLM version and reasoning effort as OnQue.
}
\label{tab:quantitative_results}
\vspace{-.1cm}    

\resizebox{\textwidth}{!}{%
\begin{tabular}{l|l|ccc|ccc|ccc}
  \toprule
  & \textbf{Dataset} & \multicolumn{3}{c|}{\textbf{Efficiency}} &
  \multicolumn{3}{c|}{\textbf{ScanRefer}} &
  \multicolumn{3}{c}{\textbf{Multi3DRefer}} \\
  \midrule

  \textbf{Category} & \textbf{Method} &
  Storage (MB)$\downarrow$ & GPU memory (GB)$\downarrow$ & Time (min)$\downarrow$ &
  3D mIoU$\uparrow$ & Acc$@$8$\uparrow$ & Acc$@$10$\uparrow$ &
  3D mIoU$\uparrow$ & Acc$@$8$\uparrow$ & Acc$@$10$\uparrow$ \\
  \midrule

  Offline &
  ReferSplat (ICML'25) &
  237.41 & 19.88 & 162 & 
  3.56 & 12.94 & 9.50 & 
  1.64 & 4.07 & 2.10 \\
  &
  ReLaGS (CVPR'26) &
  \textit{N/A} & \textit{OOM} & \textit{N/A} & 
  16.70$^{*}$ & 43.93$^{*}$ & 42.05$^{*}$ & 
  8.24$^{*}$ & 39.86$^{*}$ & 35.67$^{*}$ \\
  &
  SplatReasoner (ECCV'26)$^{\dagger}$ &
  475.81 & 13.37 & 624 & 
  11.53 & 39.94 & 35.42 & 
  4.74 & 19.28 & 15.77 \\
  &
  LEGO (ECCV'26) &
  1026.74 & 27.93 & 437 & 
  14.58 & 33.52 & 32.23 & 
  7.86 & 35.89 & 32.02 \\

  \midrule
  
  Streaming &
  EmbodiedSplat (CVPR'26) &
  178.22 & 36.44 & 25 & 
  4.67 & 17.48 & 12.55 & 
  2.10 & 4.17 & 2.97\\
  &
  \textbf{OnQue (Ours)} &
  \textbf{3.84} & \textbf{8.70} & \textbf{3} & 
  \textbf{29.41} & \textbf{63.45} & \textbf{62.17} & 
  \textbf{16.86} & \textbf{59.97} & \textbf{56.67} \\

  \bottomrule
\end{tabular}%
}

\par\vspace{.3em}

\resizebox{\textwidth}{!}{%
\begin{tabular}{l|l|ccc|ccc|ccc}
  \toprule
  & \textbf{Dataset} & \multicolumn{3}{c|}{\textbf{Efficiency}} &
  \multicolumn{3}{c|}{\textbf{ScanNet++}} &
  \multicolumn{3}{c}{\textbf{SURPRISE3D}} \\
  \midrule
  
  \textbf{Category} & \textbf{Method} &
  Storage (MB)$\downarrow$ & GPU memory (GB)$\downarrow$ & Time (min)$\downarrow$ &
  3D mIoU$\uparrow$ & Acc$@$8$\uparrow$ & Acc$@$10$\uparrow$ & 
  3D mIoU$\uparrow$ & Acc$@$8$\uparrow$ & Acc$@$10$\uparrow$ \\
  \midrule

  Offline &
  ReferSplat (ICML'25) &
  122.62 & 15.28 & 172 & 
  2.83 & 5.62 & 5.62 & 
  1.53 & 3.95 & 2.48 \\
  &
  ReLaGS (CVPR'26) &
  88.35 & 21.52 & 126 & 
  36.68 & 55.83 & 55.83 & 
  9.79 & 25.93 & 24.25 \\  
  &
  SplatReasoner (ECCV'26)$^{\dagger}$ &
  245.26 & 26.64 & 723 & 
  27.94 & 44.58 & 44.58 & 
  10.46 & 30.88 & 27.58 \\
  &
  LEGO (ECCV'26) &
  524.15 & 19.85 & 510 & 
  33.87 & 59.37 & 59.37 & 
  8.56 & 20.22 & 19.00 \\

  \midrule
  
  Streaming &
  EmbodiedSplat (CVPR'26) &
  115.25 & 37.24 & 7 &
  4.72 & 14.38 & 14.38 & 
  5.48 & 20.86 & 17.07 \\
  &
  \textbf{OnQue (Ours)} &
  \textbf{1.87} & \textbf{6.82} & \textbf{1} & 
  \textbf{44.75} & \textbf{78.75} & \textbf{78.75} & 
  \textbf{19.23} & \textbf{42.07} & \textbf{40.80} \\

  \bottomrule
\end{tabular}%
}
\vspace{-.3cm}    

\end{table*}

\section{Experiments}

\subsection{Experimental Setup}
We evaluate OnQue on four open-vocabulary 3D visual grounding benchmarks.
OnQue uses pretrained perception and reasoning models without task-specific training or scene-specific optimization of semantic representations.

\noindent\textbf{Datasets.}
We assess single-target grounding on the ScanRefer validation set~\cite{ScanRefer} (9,508 queries across 141 scenes) and multi-target grounding on the multi-target validation subset of Multi3DRefer~\cite{Multi3DRefer} (2,757 queries across 133 scenes).
These benchmarks use overlapping ScanNet~\cite{ScanNet} scenes with different referring-expression annotations.
We further assess relation-based target selection using 26 queries across eight ScanNet++ scenes~\cite{Scannetpp}.
On the same eight scenes, we evaluate spatial reasoning, including distance-based target selection, using 1,758 queries from SURPRISE3D~\cite{SURPRISE3D}.

\noindent\textbf{Evaluation Protocol.}
For a fair comparison, all methods share the same Gaussian map constructed sequentially by the streaming reconstruction component of EmbodiedSplat~\cite{EmbodiedSplat}.
Queries are issued after the full observation sequence has been processed.
The map's geometry and appearance remain fixed, while each method constructs its required semantic representations and applies its own grounding procedure.
We use the same GPT-6 Luna~\cite{GPT6LUNA} model with reasoning effort set to \texttt{low} for both OnQue and SplatReasoner~\cite{SplatReasoner}.
We measure efficiency on the largest scene in each of the ScanRefer and ScanNet++ evaluation sets, using the same scenes across methods.
We use SplatReasoner's volume-weighted Gaussian IoU scores~\cite{SplatReasoner} and average accuracy metrics equally across scenes.
Metric definitions and measurement details are provided in \textit{Suppl.} Sec.~\ref{sec:supp_metrics}.

\subsection{Open-Vocabulary 3D Visual Grounding Results}

\noindent\textbf{Grounding Accuracy.}
We evaluate whether query-specific object and relation construction supports accurate grounding from the same accumulated scene evidence.
Table~\ref{tab:quantitative_results} shows that OnQue leads all three metrics across all four benchmarks, with relative gains of at least 22.0\% in 3D mIoU and 32.6\% in Acc@10 over the strongest reported baseline for each metric and benchmark.
On Multi3DRefer, the relative gains over the reported ReLaGS scores reach 104.6\% in 3D mIoU and 58.9\% in Acc@10.

Despite retaining detailed semantic representations offline or incrementally (Fig.~\ref{fig:comparison} (a, c)), ReferSplat~\cite{ReferSplat} and EmbodiedSplat~\cite{EmbodiedSplat} obtain lower grounding accuracy than OnQue.
The offline grounding methods in Fig.~\ref{fig:comparison} (b) use precomputed scene graphs with hierarchical and spatial relations~\cite{LEGO,ReLaGS}, or combine semantic retrieval with novel-view reasoning~\cite{SplatReasoner}.
OnQue instead uses \emph{agent-guided box prompting} to segment query-relevant target and anchor candidates, evaluates their spatial relations in Q-Graph, and reviews the resulting grounding against the query (Fig.~\ref{fig:comparison} (d)).
This allows both object regions and spatial relations to be revised to match the query, addressing errors that can propagate from candidate grounding to target selection.
Fig.~\ref{fig:Qualitative} shows closer agreement with GT and limited non-target coverage.
Additional qualitative results are available in the demo video on our project page \url{https://cau-vilab.github.io/OnQue/}.

\noindent\textbf{Computational Cost.}
Across the two scenes, OnQue reduces persistent storage, peak GPU memory usage, and processing time by at least 97.8\%, 34.9\%, and 85.7\%, respectively, relative to the best baseline for each metric and scene (Table~\ref{tab:quantitative_results}).
The approaches in Fig.~\ref{fig:comparison} (a--c) incur costs for constructing and retaining detailed semantic features or scene graphs, whether built offline or updated incrementally.
In contrast, OnQue reuses the Gaussian map through \emph{on-demand view rendering}, retaining camera information and image-level CLIP features rather than original RGB observations.
Detailed object and relation representations are constructed only for the current query and discarded through Q-Release after grounding.

Fig.~\ref{fig:comparison} (e) plots processing time and persistent storage on logarithmic axes for the largest ScanRefer scene (scene0050\_00) over 1K--4.6K observed frames.
OnQue maintains substantially lower costs across the measured frame counts and achieves higher mIoU on the scene's queries after the full sequence.
Together with Table~\ref{tab:quantitative_results}, these results support separating PSM from TSS for accurate query-adaptive grounding with lower persistent storage and computational costs.


\section{Ablation Studies}
We examine how agent roles, segmentation prompts, reference-image storage, and the review policy affect grounding accuracy and efficiency on ScanRefer.
We evaluate agent contributions on the full ScanRefer validation set.
The review-attempt and component ablations use the same fixed subset of 1,049 validation queries.

\subsection{Agent Ablation}

\begin{table}[t]
\centering

\caption{
\textbf{Agent Contributions.}
We progressively add the \edgeagentplain{} and then the \reviewagentplain{} to the \nodeagentplain{}, evaluating each configuration.
The Edge Agent yields larger gains on Multiple than on Unique, while the Review Agent further improves mIoU and Acc@10 in both subsets.
}
\label{tab:Agent ablation}
\vspace{-.1cm}    

\resizebox{\linewidth}{!}{
\begin{tabular}{l|cc|cc|cc}
  \toprule
  \textbf{Configuration} &
  \multicolumn{2}{c|}{\textbf{Unique}} &
  \multicolumn{2}{c|}{\textbf{Multiple}} &
  \multicolumn{2}{c}{\textbf{Overall}} \\
  \midrule
  
  \textbf{Method} &
  mIoU$\uparrow$ & Acc$@$10$\uparrow$ &
  mIoU$\uparrow$ & Acc$@$10$\uparrow$ &
  mIoU$\uparrow$ & Acc$@$10$\uparrow$ \\
  \midrule

  (a) Node Agent &
  35.29 & 74.83 &
  24.64 & 52.10 &
  27.12 & 56.89 \\

  (b) Node + Edge Agents &
  35.50 & 75.33 &
  25.73 & 55.30 &
  28.04 & 59.57 \\

  \textbf{(c) OnQue (Ours)} &
  \textbf{36.14} & \textbf{77.04} &
  \textbf{27.33} & \textbf{58.19} &
  \textbf{29.41} & \textbf{62.17} \\

  \bottomrule
\end{tabular}}
\end{table}

\begin{figure}[!t]
    \centering
    \includegraphics[width=0.98\linewidth]{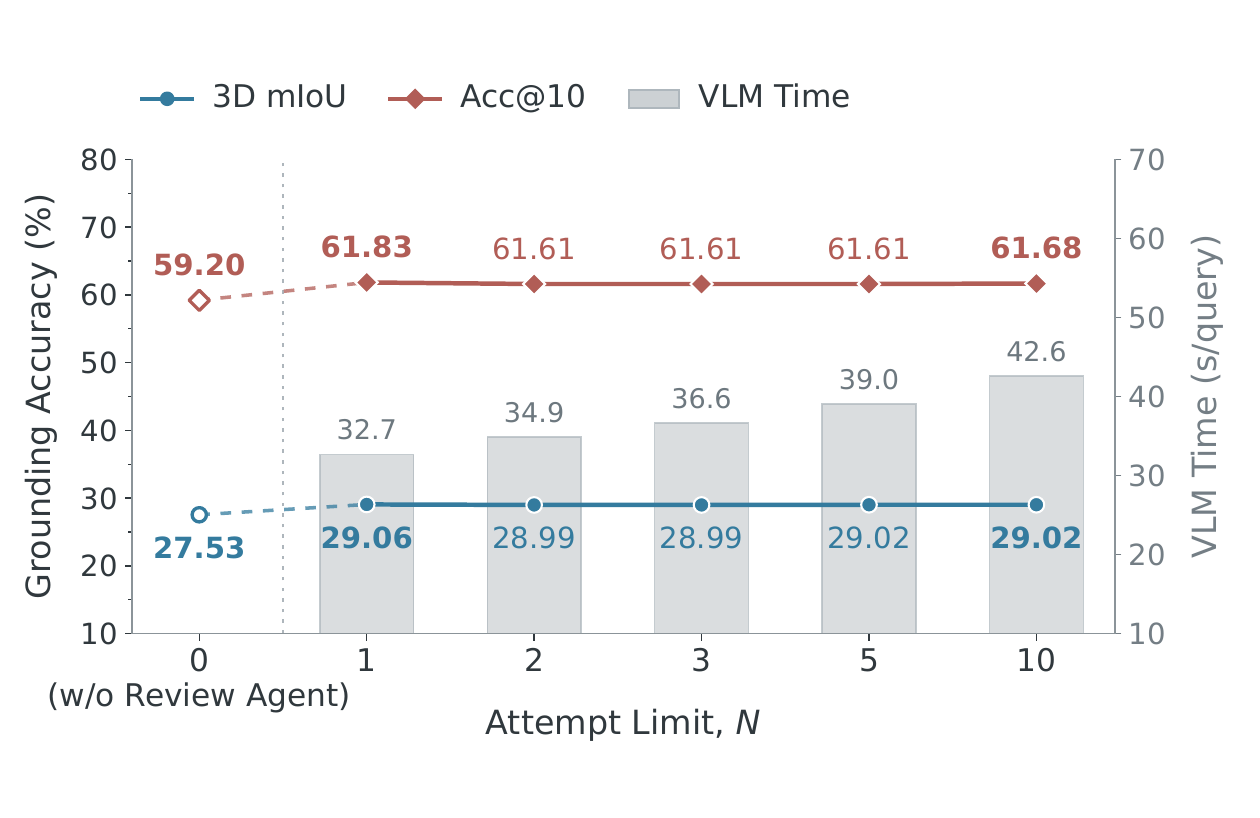}
    \vspace{-.5cm}
    \caption{
    \textbf{Review Attempt Limit.}
    We vary the attempt limit $N$ per correction under the same relevant evidence, including the first corrective attempt.
    A limit of one yields the highest measured grounding accuracy, while larger limits increase VLM time per query without further accuracy gains.
    }
    \label{fig:Review_agent ablation}
\end{figure}


\noindent\textbf{Agent Contributions.}
We successively add the \edgeagentplain{} and \reviewagentplain{} to the \nodeagentplain{} to assess spatial-relation evaluation and targeted revisions (Tab.~\ref{tab:Agent ablation}).
We report ScanRefer's official Unique/Multiple split~\cite{ScanRefer}, which distinguishes single-target queries by whether the target's semantic category has one or multiple instances in the scene.

The Node-only configuration (Tab.~\ref{tab:Agent ablation} (a)) selects the target candidate with the highest initial SAM score.
Adding the \edgeagentplain{} (Tab.~\ref{tab:Agent ablation} (b)) yields a 6.1\% relative improvement in Acc@10 on Multiple, compared with 0.7\% on Unique, consistent with its role in distinguishing same-category candidates through spatial relations.
Adding the \reviewagentplain{} (Tab.~\ref{tab:Agent ablation} (c)) yields further relative gains of 4.9\% in overall 3D mIoU and 4.4\% in Acc@10, with both metrics improving on both subsets.
These gains support combining candidate grounding with spatial-relation evaluation and evidence-based targeted revisions.

\noindent\textbf{Review Attempt Limit.}
\label{main:Review_attempt_limit}
Repeated correction attempts can yield diminishing returns or even reduce accuracy~\cite{CRITIC,Huang2024SelfCorrection}.
We vary the attempt limit $N$ per correction under unchanged relevant evidence over 1, 2, 3, 5, and 10, while keeping the remaining review policy unchanged.
Here, $N$ counts corrective attempts after initial grounding.
In Fig.~\ref{fig:Review_agent ablation}, a limit of one yields relative gains of 5.6\% in 3D mIoU and 4.4\% in Acc@10 over the configuration without the \reviewagentplain{}.
Larger limits increase VLM time per query while yielding lower accuracy than the one-attempt setting.
We therefore set the default attempt limit to one, allowing further attempts only with additional relevant evidence or verified changes to adopted object correspondences or roles.

\begin{table}[t]
\centering

\caption{
\textbf{Component Ablation.}
We individually ablate components while retaining all agents.
We evaluate accuracy on the same fixed ScanRefer validation subset and persistent storage on the largest scene.
\emph{Agent-guided box prompting} improves accuracy, and Q-Release reduces storage without changing accuracy.
\emph{On-demand view rendering} reduces storage at a small accuracy cost relative to stored RGB keyframes.
}
\label{tab:Components Ablation}

\resizebox{\linewidth}{!}{
\begin{tabular}{l|cccc}
  \toprule

  \textbf{Method} &
  Storage (MB)$\downarrow$ & mIoU$\uparrow$ & Acc$@$8$\uparrow$ & Acc$@$10$\uparrow$ \\
  \midrule
  
  (a) w/o \emph{agent-guided box prompting} &
  3.84 & 25.30 & 52.80 & 51.66 \\

  (b) w/o Q-Release &
  25.06 & 29.06 & 63.00 & 61.83 \\
  
  (c) w/o \emph{on-demand view rendering} &
  119.03 & 29.81 & 64.76 & 63.06 \\

  \textbf{(d) OnQue (Ours)} &
  3.84 & 29.06 & 63.00 & 61.83 \\

  \bottomrule
\end{tabular}}

\end{table}


\subsection{Component Ablation}
We evaluate \emph{agent-guided box prompting} (Sec.~\ref{sec:Node_Agent}), Q-Release (Sec.~\ref{sec:Review_Agent}), and \emph{on-demand view rendering} (Sec.~\ref{sec:persistent_memory}) by changing one design choice at a time while retaining all agents (Tab.~\ref{tab:Components Ablation}).
Persistent storage is measured on the same largest ScanRefer scene (scene0050\_00) for all variants, excluding the shared Gaussian map.

\noindent\textbf{Agent-guided Box Prompting.}
Compared with text prompting for SAM3 (Tab.~\ref{tab:Components Ablation} (a)), \emph{agent-guided box prompting} improves 3D mIoU and Acc@10 by 14.9\% and 19.7\%, respectively, without increasing persistent storage.
This supports using the \nodeagentplain{} to localize query-relevant target and anchor candidates before segmentation.

\noindent\textbf{Q-Release.}
Without Q-Release, query-specific Q-Graphs are retained across queries (Tab.~\ref{tab:Components Ablation}(b)).
Discarding these graphs after grounding reduces persistent storage from 25.06 to 3.84\,MB, an 84.7\% reduction, with unchanged grounding accuracy in this evaluation.

\noindent\textbf{On-demand View Rendering.}
We replace rendered reference images with stored original RGB keyframes at the same retrieved camera poses (Tab.~\ref{tab:Components Ablation}(c)).
Compared with this variant, OnQue reduces persistent storage by 96.8\% (119.03 to 3.84\,MB), with a 2.5\% relative decrease in 3D mIoU.
These results support our storage-efficient design, which retains camera information and image-level CLIP features alongside the Gaussian map for \emph{on-demand view rendering} rather than accumulating RGB keyframes.

\section{Conclusion}
\label{sec:conclusion}
We presented OnQue, a novel agentic memory framework for efficient open-vocabulary 3D visual grounding from streaming observations.
The framework separates PSM from TSS, reusing the Gaussian map for \emph{on-demand view rendering} while constructing only query-specific object and relation representations.
Q-Graph associates candidate objects and parts with Gaussian regions and uses visual and geometric evidence to evaluate spatial relations for target selection.
The \reviewagentplain{} checks grounding results against the query and guides targeted revisions, comparing proposed changes with the current result before adoption.
Q-Release then discards Q-Graph while retaining PSM for subsequent queries.
Using the same Gaussian map, OnQue achieves higher grounding accuracy across four benchmarks and lower processing time, persistent storage, and peak GPU memory usage.
These results support jointly designing what embodied agents retain and how they use that memory for accurate and efficient grounding.

{
    \small
    \bibliographystyle{ieeenat_fullname}
    \bibliography{main}
}

\clearpage

\twocolumn[
    \begin{center}
        \Large\textbf{Supplementary Material}
    \end{center}
    \vspace{0.5em}
]


\etocdepthtag.toc{supplementary}

\begingroup
    \small

    \makeatletter
    \patchcmd{\l@section}{1.5em}{2.2em}{}{}
    \makeatother

    \etocsettagdepth{main}{none}
    \etocsettagdepth{supplementary}{subsection}
    \etocsetnexttocdepth{subsection}
    \etocsettocstyle{\section*{Contents}}{}
    \tableofcontents
\endgroup

\medskip

\section{Implementation Details}
We detail the mask-to-Gaussian association and novel-view refinement used in Main. Alg.~\ref{alg:qgraph_construction}, followed by the evidence-guided review and termination rules used in Main. Alg.~\ref{alg:review_release}.
For a query arriving at time $t$, we use the Gaussian map $\mathcal{G}_t$ reconstructed from observations $o_{1:t}$ available at query arrival.
Query-time grounding updates candidate regions and query-specific evidence while preserving the geometry and appearance of $\mathcal{G}_t$.

\begin{algorithm}[t]
\caption{\textit{NVSRefine}: NVS-based Gaussian Region Refinement}
\label{alg:node_nvs}
\footnotesize
\begin{algorithmic}[1]
\Require Gaussian map $\mathcal{G}_t$ available at query time $t$;
         initial regions
         $\{\mathcal{G}_c^{\mathrm{init}}\}_{c\in\mathcal{C}}$;
         reference masks $\{M_{cv}\}$;
         cameras $\{\Pi_v\}_{v\in\mathcal{V}}$
\Ensure Refined regions
        $\mathcal{G}_c^{\mathrm{init}}
        \subseteq\mathcal{G}_c\subseteq\mathcal{G}_t$
        for all $c\in\mathcal{C}$;
        unchanged $\mathcal{G}_t$

\State $\mathcal{V}_c^{\mathrm{nvs}}\gets\varnothing$
       for all $c\in\mathcal{C}$

\For{$v\in\mathcal{V}$}
    \label{ln:nvs_views_begin}

    \State $\mathcal{C}_v\gets
           \{c\in\mathcal{C}:
           M_{cv}\text{ is defined},\ |M_{cv}|>0\}$
           \label{ln:nvs_candidates_begin}

    \State $\mathcal{C}_v\gets
           \{c\in\mathcal{C}_v:
           |\operatorname{\mathit{ProjectMask}}
           (\mathcal{G}_c^{\mathrm{init}},\Pi_v)|>0\}$

    \State \textbf{if} $\mathcal{C}_v=\varnothing$
           \textbf{then continue}
           \label{ln:nvs_candidates_end}

    \State $\mathcal{N}_v\gets
           \operatorname{\mathit{NovelCameras}}
           (\Pi_v,
           \{\mathcal{G}_c^{\mathrm{init}}\}_{c\in\mathcal{C}_v})$
           \label{ln:nvs_cameras}

    \For{each indexed camera $(u,\Pi_u)\in\mathcal{N}_v$}

        \State $(I_u,\{w_{gu}\}_g)\gets
               \operatorname{\mathit{Render}}
               (\mathcal{G}_t,\Pi_u)$
               \label{ln:nvs_render}

        \For{$c\in\mathcal{C}_v$}

            \State $P_{cu}\gets
                   \operatorname{\mathit{ProjectMask}}
                   (\mathcal{G}_c^{\mathrm{init}},\Pi_u)$
                   \label{ln:nvs_projection}

            \State \textbf{if} $|P_{cu}|=0$
                   \textbf{then continue}
                   \label{ln:nvs_prompt_begin}

            \State $b_{cu}\gets
                   \operatorname{\mathit{BoundingBox}}(P_{cu})$

            \State $M_{cu}\gets
                   \operatorname{\mathit{RunSAM3}}(I_u,b_{cu})$
                   \Comment{highest predicted IoU}
                   \label{ln:nvs_sam}

            \If{$|M_{cu}\cap P_{cu}|>0$}
                \label{ln:nvs_accept}

                \State \textbf{Compute} $F_{gc}^{u},B_{gc}^{u}$
                       \Comment{Eq.~\ref{eq:node_mask_contributions}}
                       \label{ln:nvs_contributions}

                \State $\mathcal{V}_c^{\mathrm{nvs}}\gets
                       \mathcal{V}_c^{\mathrm{nvs}}\cup\{u\}$
                       \label{ln:nvs_record_view}

            \EndIf
        \EndFor
    \EndFor
\EndFor
\label{ln:nvs_views_end}

\For{$c\in\mathcal{C}$}
    \State $\mathcal{G}_c\gets
           \mathcal{G}_c^{\mathrm{init}}
           \cup\mathcal{H}_c(\mathcal{V}_c^{\mathrm{nvs}},2)$
           \Comment{Eq.~\ref{eq:node_multiview_support2}}
           \label{ln:nvs_region_update}
\EndFor

\State \Return $\{\mathcal{G}_c\}_{c\in\mathcal{C}}$

\end{algorithmic}
\end{algorithm}

\subsection{Gaussian Region Construction and NVS Refinement}
\label{sec:supp_node_regions}

\noindent\textbf{Mask-to-Gaussian Association.}
We associate candidate masks with Gaussian regions by comparing rendering contributions inside and outside the masks~\cite{FlashSplat,ZeroSplat}.
Let $M_{cv}(p)\in\{0,1\}$ denote the selected SAM3 mask for candidate $c$ in view $v$.
The renderer computes the per-pixel contribution as $w_{gv}(p)=\alpha_{gv}(p)\prod_{h\prec_v g}(1-\alpha_{hv}(p))$
through front-to-back alpha compositing~\cite{3DGS}.
Here, $\alpha_{gv}(p)$ combines the opacity of Gaussian $g$ with its projected 2D Gaussian response, and $h\prec_v g$ denotes Gaussians preceding $g$ in the renderer's depth order.
The product accounts for accumulated transmittance.
The inside- and outside-mask contributions are
\begin{equation}
\begin{aligned}
F_{gc}^{v} &= \sum_p w_{gv}(p)M_{cv}(p),\\
B_{gc}^{v} &= \sum_p w_{gv}(p)\bigl(1-M_{cv}(p)\bigr).
\end{aligned}
\label{eq:node_mask_contributions}
\end{equation}
Only views with a nonempty mask assigned to candidate $c$ contribute to its region construction.

\noindent\textbf{Multi-view Gaussian Selection.}
A view supports Gaussian $g$ for candidate $c$ when $F_{gc}^{v}>B_{gc}^{v}$.
For a set of candidate-associated views $\mathcal{U}$, we select Gaussians whose accumulated inside-mask contribution exceeds the outside-mask contribution and that receive support from at least $k$ views:
\begin{equation}
\begin{aligned}
\mathcal{H}_c(\mathcal{U},k)
=\bigl\{g\in\mathcal{G}_t:\;&
\sum_{v\in\mathcal{U}}F_{gc}^{v}
>
\sum_{v\in\mathcal{U}}B_{gc}^{v},\\
&\sum_{v\in\mathcal{U}}
\mathbf{1}[F_{gc}^{v}>B_{gc}^{v}]
\geq k
\bigr\},
\end{aligned}
\label{eq:node_multiview_support}
\end{equation}
where $\mathbf{1}[\cdot]$ is the indicator function.
Let $\mathcal{V}_c^{\mathrm{ref}}$ index the reference views with nonempty masks and $\mathcal{V}_c^{\mathrm{nvs}}$ the novel views with accepted masks.
The initial and refined regions are
\begin{equation}
\begin{aligned}
\mathcal{G}_c^{\mathrm{init}}
&=\mathcal{H}_c(\mathcal{V}_c^{\mathrm{ref}},1),\\
\mathcal{G}_c
&=\mathcal{G}_c^{\mathrm{init}}
\cup\mathcal{H}_c(\mathcal{V}_c^{\mathrm{nvs}},2).
\end{aligned}
\label{eq:node_multiview_support2}
\end{equation}
Reference and novel-view contributions are aggregated separately.
This NVS expansion preserves the initial region, while additions require support from at least two novel views (Alg.~\ref{alg:node_nvs}. L\ref{ln:nvs_region_update}).

\noindent\textbf{Projection-guided NVS Refinement.}
To supplement the limited coverage of reference images, \textit{NVSRefine} obtains additional segmentation evidence from nearby novel views.
Let $\Pi_v$ denote the pose and intrinsics of reference camera $v$.
We retain eligible candidates $\mathcal{C}_v$ with both a nonempty reference mask and a nonempty projection of their initial Gaussian region in view $v$ (Alg.~\ref{alg:node_nvs}. L\ref{ln:nvs_candidates_begin}--\ref{ln:nvs_candidates_end}).
For each reference camera with eligible candidates, \textit{NovelCameras} generates six cameras by translating along the positive and negative local axes while preserving rotation and intrinsics (Alg.~\ref{alg:node_nvs}. L\ref{ln:nvs_cameras}).
Each synthesized view is assigned a unique index $u$ across reference cameras.

At each novel camera $\Pi_u$, we render the full scene and obtain a binary projection mask $P_{cu}$ of each eligible candidate's initial region (Alg.~\ref{alg:node_nvs}. L\ref{ln:nvs_render}--\ref{ln:nvs_projection}).
When $P_{cu}$ is nonempty, its bounding box prompts SAM3 on the full rendered image, and we select the mask with the highest predicted IoU (Alg.~\ref{alg:node_nvs}. L\ref{ln:nvs_prompt_begin}--\ref{ln:nvs_sam}).
We accept the selected mask only if it shares at least one pixel with $P_{cu}$.
For each accepted mask, we compute the contributions in Eq.~\ref{eq:node_mask_contributions} using the entire mask and add $u$ to $\mathcal{V}_c^{\mathrm{nvs}}$ (Alg.~\ref{alg:node_nvs}. L\ref{ln:nvs_accept}--\ref{ln:nvs_record_view}).
The projection localizes the candidate, while the full SAM3 mask allows segmentation beyond the projected initial region.
NVS images are used for segmentation and Gaussian-region refinement, not as direct agent inputs.

\begin{algorithm}[t]
\caption{\textit{NextRequest}: Evidence-Guided Request Selection}
\label{alg:next_request}
\footnotesize
\begin{algorithmic}[1]
\Require Feedback $\mathcal{F}$; Q-Graph $\mathcal{Q}$
         with evidence, execution history, and acquisition budgets;
         attempt limit $N$
\Ensure Next request $f\in\mathcal{F}$, or $\varnothing$

\For{each $f\in\mathcal{F}$ with available inputs}
    \label{ln:nr_ready}
    \If{$f$ requests additional evidence}
        \If{$\operatorname{\mathit{CanAcquire}}(f,\mathcal{Q})$}
            \label{ln:nr_available}
            \State \Return $f$
                   \Comment{acquire evidence}
                   \label{ln:nr_acquire}
        \EndIf
    \Else
        \State $n\gets
               \operatorname{\mathit{Attempts}}(f,\mathcal{Q})$
               \Comment{same correction and evidence}
               \label{ln:nr_context}
        \State \textbf{if} $n<N$ \textbf{then return} $f$
               \label{ln:nr_limit}
               \label{ln:nr_correct}
    \EndIf
\EndFor

\State \Return $\varnothing$
       \label{ln:nr_exhausted}
\end{algorithmic}
\end{algorithm}

\subsection{Evidence-Guided Review and Termination}
\label{sec:supp_review_termination}
To verify target selection and the acquired Gaussian regions against $q_t$, the \reviewagentplain{} combines three complementary forms of evidence.
\emph{2D visual evidence} from SAM-marked reference images supports object identification, while \emph{3D geometric evidence} from candidate measurements supports spatial-relation assessment.
For \emph{2D--3D evidence}, we render each target or anchor Gaussian region separately at the reference camera poses.
The \reviewagentplain{} compares the object-only renders with the corresponding SAM-marked reference images to check whether the acquired 3D regions match the objects and parts identified in 2D (Main. Alg.~\ref{alg:review_release}. L\ref{ln:rv_inspect}).

Review feedback identifies object, region, or relation errors for targeted correction.
To limit repeated correction under unchanged relevant evidence, we allow at most $N$ attempts per correction type for the same error and affected object or relation.
We use $N=1$ by default based on the attempt-limit ablation (Main. Fig.~\ref{fig:Review_agent ablation}).
Further attempts require additional evidence relevant to the correction or changes to the relevant object correspondences or roles that have been confirmed by the \reviewagentplain{} and adopted in Q-Graph.

\textit{NextRequest} selects a request for evidence acquisition or targeted correction (Main. Alg.~\ref{alg:review_release}. L\ref{ln:rv_request}).
An evidence-acquisition request is returned when relevant unused sources and request budget remain (Alg.~\ref{alg:next_request}. L\ref{ln:nr_available}--\ref{ln:nr_acquire}).
For a correction, $n$ counts completed attempts for the same error, affected object or relation, and correction type under the current supporting evidence; the request is returned when $n<N$ (Alg.~\ref{alg:next_request}. L\ref{ln:nr_context}--\ref{ln:nr_correct}).
Counts include rejected revisions and remain linked to the supporting evidence when boxes, masks, or renders change.
Follow-up corrections apply the same check using the evidence actually obtained.
The main loop terminates when the current result is approved or \textit{NextRequest} returns $f=\varnothing$, indicating that executable requests are exhausted (Main. Alg.~\ref{alg:review_release}. L\ref{ln:rv_loop}--\ref{ln:rv_exhausted}; Alg.~\ref{alg:next_request}. L\ref{ln:nr_exhausted}).
In both cases, the algorithm returns the currently adopted target Gaussian regions (Main. Alg.~\ref{alg:review_release}. L\ref{ln:rv_output_set}--\ref{ln:rv_output}).

\section{Evaluation Setup}
\label{sec:supp_evaluation_setup}

All local GPU computations use a single NVIDIA A6000 GPU with 48\,GB of memory.
Based on the ablation results in Tab.~\ref{tab:flow_keyframe_ablation}, we set the displacement-score threshold to 50 for the optical-flow-based keyframe selection policy in Sec.~\ref{sec:persistent_memory}.
We use CLIP ViT-L/14@336px~\cite{CLIP} for image and text encoding and select the SAM3 mask with the highest predicted IoU for each box prompt.
By default, the \nodeagentplain{}, \edgeagentplain{}, and \reviewagentplain{} use GPT-6 Luna through separate calls with role-specific instructions provided in Sec.~\ref{sec:supp_agent_prompts}.

\noindent\textbf{NVS Parameters.}
We translate each eligible reference camera along its local axes while preserving rotation and intrinsics (Alg.~\ref{alg:node_nvs}. L\ref{ln:nvs_cameras}).
Translation magnitudes are $d_v\tan15^\circ$ for left/right and up/down, and $0.2d_v$ for forward/backward.
For reference camera $v$, $d_v$ is the distance from its center to the coordinate-wise median of the Gaussian centers in $\bigcup_{c\in\mathcal{C}_v}\mathcal{G}_c^{\mathrm{init}}$.
Here, $\mathcal{C}_v$ contains the candidates with both a nonempty reference mask and a nonempty projection of their initial region (Alg.~\ref{alg:node_nvs}. L\ref{ln:nvs_candidates_begin}--\ref{ln:nvs_candidates_end}).

\section{Evaluation Protocol and Metrics}
\label{sec:supp_metrics}

We report grounding accuracy using 3D mIoU, Acc@8, and Acc@10, and efficiency using persistent storage (MB), peak GPU memory usage (GB), and processing time (min).

\noindent\textbf{Grounding Accuracy.}
Query-level scores follow SplatReasoner's volume-weighted Gaussian evaluation protocol~\cite{SplatReasoner}, including its instance-aware scoring for Multi3DRefer~\cite{Multi3DRefer}.
Within each scene, 3D mIoU is the mean query-level score, and Acc@8 and Acc@10 are the percentages of queries with scores greater than 0.08 and 0.10, respectively.
Each metric is then averaged equally across scenes.

\noindent\textbf{Efficiency and Processing Time.}
For the main efficiency comparison, we use the largest scene in each of the ScanRefer and ScanNet++ evaluation sets, with the same scene and query across methods.
Each run evaluates a single query issued at time $T$, after the full observation sequence has been processed.
To control for reconstruction quality, all methods use the same preconstructed Gaussian map $\mathcal{G}_T$, whose geometry and appearance remain fixed.
Processing time includes scene-specific preparation and query-time grounding up to the final prediction.
Gaussian reconstruction and ground-truth-based evaluation are excluded from the reported processing time.
We count the full preparation cost once for this single query, with no reuse of previous-query outputs.

\noindent\textbf{Persistent Storage and Peak GPU Memory Usage.}
Persistent storage measures the scene data retained for grounding, excluding the shared Gaussian map.
For OnQue, this comprises camera poses and intrinsics, image-level CLIP features, and associated metadata.
This storage measure excludes temporary rendering and segmentation caches, evaluation outputs, and analysis logs.
Peak GPU memory usage is measured on the local GPU and excludes server-side memory used by remotely hosted VLMs.

\section{Step-by-Step Grounding Examples}
\label{sec:supp_step_by_step}

Figure~\ref{fig:supp_pipeline}  illustrates OnQue's query-time execution on \textbf{(A)} ScanRefer, \textbf{(B)} ScanNet++, \textbf{(C)} Multi3DRefer, and \textbf{(D)} SURPRISE3D.
Each example follows retrieval and on-demand view rendering from persistent spatial memory, Q-Graph construction, and review through approval or targeted revisions.
After returning the target Gaussian regions, Q-Release discards Q-Graph while retaining persistent spatial memory.


\begin{table}[t]
    \centering
    \footnotesize
    \setlength{\tabcolsep}{2pt}
    \renewcommand{\arraystretch}{1.0}

    \caption{
        \textbf{Optical flow threshold and keyframe ablations.}
        We vary the optical-flow threshold for keyframe selection (top) and the number of initially retrieved keyframe poses (bottom).
        Results are obtained from independent runs on ScanRefer.
        }
    \label{tab:flow_keyframe_ablation}

    \begin{tabularx}{\linewidth}{
        @{}c|c|*{3}{>{\centering\arraybackslash}X}@{}
    }
        \toprule



        \textbf{Parameter}
        & \textbf{Value}
        & 3D-mIoU$\uparrow$
        & Acc@8$\uparrow$
        & Acc@10$\uparrow$ \\

        \midrule

        \multirow[c]{4}{*}{
            \shortstack[c]{Optical flow\\threshold}
        }
        & 25   & 29.10 & 62.28 & 60.79 \\
        & 37.5 & 28.94 & 63.00 & 61.58 \\
        & 50   & 29.30 & 63.34 & 61.71 \\
        & 75   & 29.22 & 62.86 & 61.02 \\

        \midrule

        \multirow[c]{5}{*}{
            \shortstack[c]{Number of\\keyframes}
        }
        & 1  & 24.93 & 54.59 & 53.53 \\
        & 3  & 27.27 & 58.97 & 57.27 \\
        & 5  & 30.20 & 64.64 & 63.29 \\
        & 10 & 28.99 & 62.92 & 61.21 \\
        & 20 & 29.63 & 63.93 & 62.36 \\

        \bottomrule
    \end{tabularx}
\end{table}
\newpage

\section{Additional Ablations}
The ablation studies are executed independently, with agent responses generated anew in each run.
Evaluations of the same nominal configuration can therefore yield different grounding results across experiments.

\begin{figure}[t]
    \centering

    \includegraphics[
        page=1,
        width=0.85\columnwidth
    ]{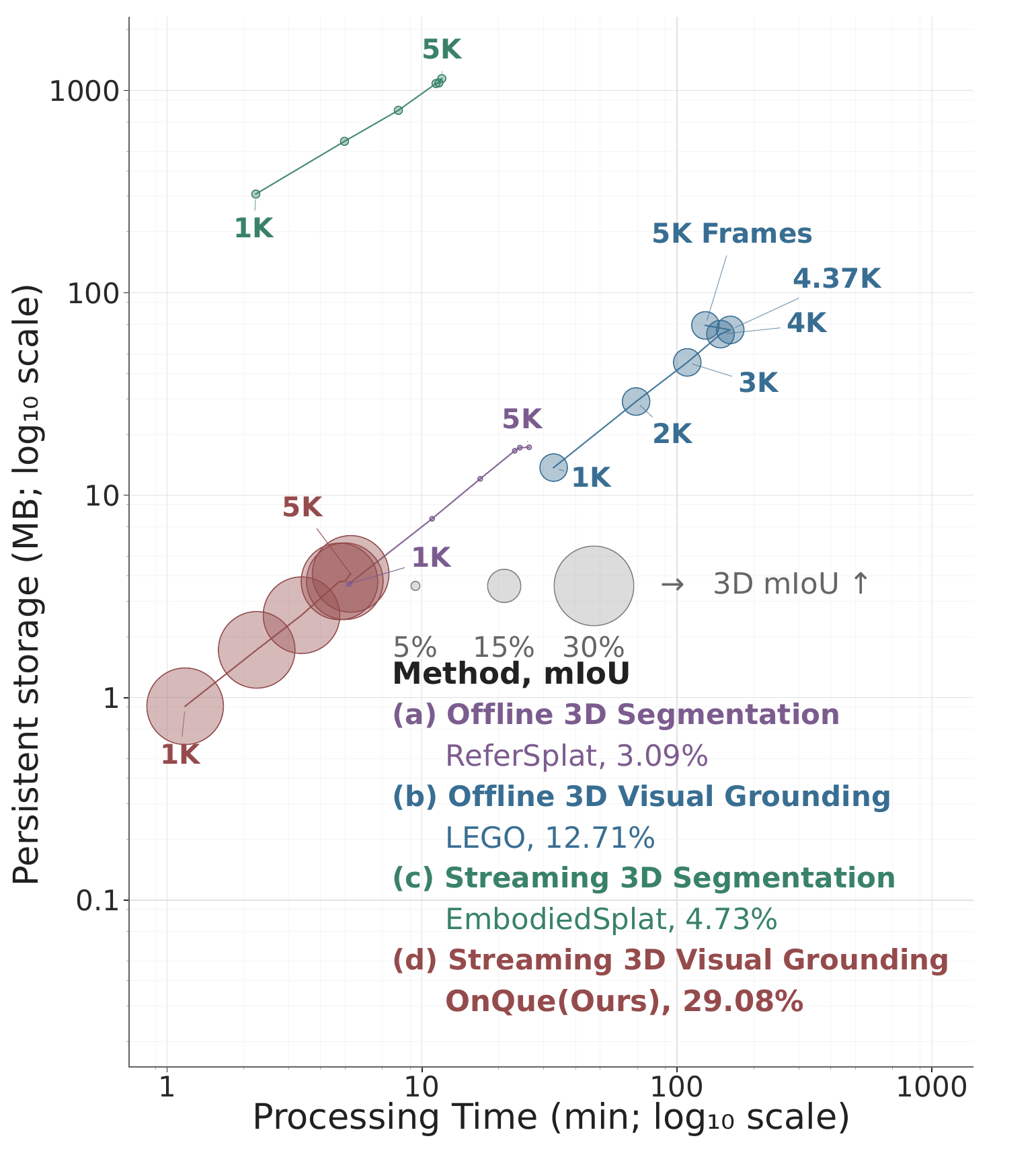}
    \par\smallskip
    {\footnotesize\textbf{(a)} Longest sequences}

    \par\medskip

    \includegraphics[
        page=2,
        width=0.85\columnwidth
    ]{figure/scene_size.pdf}
    \par\smallskip
    {\footnotesize\textbf{(b)} Shortest sequences}

    \caption{
    \textbf{Efficiency across observation-sequence lengths.}
    We extend Main Fig.~\ref{fig:comparison}(e) to the ten ScanRefer validation scenes with \textbf{(a)} the most and \textbf{(b)} the fewest observed frames.
    Points show mean processing time and persistent storage at 1,000-frame and 100-frame intervals, respectively.
    Both axes use logarithmic scales; marker size indicates scene-averaged 3D mIoU after the full observation sequence.
    Persistent storage excludes the shared Gaussian map.
    OnQue achieves the lowest measured costs and the highest grounding accuracy in both groups.
    }
    \label{fig:supp_scene_scaling}
\end{figure}

\subsection{Efficiency across Observation-Sequence Lengths}
\label{sec:supp_scene_scaling}

We extend the single-scene analysis in Main. Fig.~\ref{fig:comparison} (e) to the ten ScanRefer validation scenes with the most observed frames and the ten with the fewest (Fig.~\ref{fig:supp_scene_scaling}).
For the two groups, we measure processing time and persistent storage at 1,000-frame and 100-frame intervals, respectively, and average the measurements within each group.
We follow the same cost definitions as the main comparison: persistent storage excludes the shared Gaussian map, and processing time excludes Gaussian reconstruction.
Grounding accuracy is averaged equally across scenes after processing each scene's full observation sequence.

OnQue maintains substantially lower processing time and persistent storage across the evaluated observation counts in both groups.
It also achieves the highest scene-averaged 3D mIoU, with 29.08 for the longest sequences and 38.97 for the shortest.
These results extend the efficiency advantage beyond the largest individual scene to both ends of the observation-sequence-length distribution.
They support separating persistent spatial memory from transient semantic structure: OnQue reuses the Gaussian map for on-demand view rendering and releases query-specific Q-Graphs after grounding.

\subsection{Hyperparameter Ablations}
\label{sec:supp_hyperparameters}

We evaluate the optical-flow threshold for keyframe selection and the number of keyframe poses initially retrieved for on-demand view rendering on ScanRefer (Tab.~\ref{tab:flow_keyframe_ablation}).

\noindent\textbf{Optical-flow Threshold.}
We vary the displacement-score threshold over 25, 37.5, 50, and 75.
The measured 3D mIoU ranges from 28.94 to 29.30.
A threshold of 50 achieves the highest measured accuracy in this sweep and is used as the default.

\noindent\textbf{Number of Retrieved Keyframes.}
We vary the number of CLIP-ranked keyframes over 1, 3, 5, 10, and 20.
Five keyframe poses achieve the highest measured accuracy in this sweep, with 30.20 in 3D mIoU and 63.29 in Acc@10.
The settings with ten and twenty poses yield lower measured accuracy, supporting five initial reference images as the default.

\begin{table}[t]
\centering

\caption{
    \textbf{Backbone Ablation.}
    We compare VLMs used by the three agents (top) and streaming Gaussian reconstruction backbones (bottom).
    Parentheses report rendering PSNR in dB.
    Results are obtained from independent runs.
}
\label{tab:Backbone Ablation.}

\resizebox{\linewidth}{!}{
\begin{tabular}{l|l|ccc}
  \toprule
  
  \textbf{Category} & \textbf{Method} &
  3D-mIoU$\uparrow$ & Acc$@$8$\uparrow$ & Acc$@$10$\uparrow$ \\
  \midrule

  VLM version&
  Qwen3-VL-8B-Instruct &
  7.30 & 22.87 & 21.38 \\
  &
  Qwen3.5-27B &
  19.46 & 52.43 & 49.94 \\
  &
  GPT-6 Luna &
  28.94 & 63.00 & 61.58 \\

  \midrule
  
  Streaming GS &
  i3DGS (14.43) &
  12.71 & 43.54 & 40.23 \\
  &
  GaME (24.18) &
  37.03 & 64.04 & 63.54 \\
  &
  EmbodiedSplat (20.63)&
  28.94 & 63.00 & 61.58 \\

  \bottomrule
\end{tabular}}
\label{tab:combined}
\end{table}


\subsection{Backbone Ablations}
\label{sec:supp_backbones}

We examine the effects of VLM choice and Gaussian reconstruction backbone on OnQue (Tab.~\ref{tab:combined}).

\noindent\textbf{Vision--language Model.}
We compare Qwen3-VL-8B-Instruct, Qwen3.5-27B, and GPT-6 Luna as the VLM used by the \nodeagentplain{}, \edgeagentplain{}, and \reviewagentplain{}.
GPT-6 Luna achieves the highest measured accuracy, followed by Qwen3.5-27B and Qwen3-VL-8B-Instruct.
With Qwen3.5-27B, OnQue achieves 19.46 in 3D mIoU and 49.94 in Acc@10, retaining 81.1\% of the default configuration's Acc@10.

\noindent\textbf{Streaming Gaussian Reconstruction.}
We evaluate OnQue using Gaussian maps reconstructed by i3DGS~\cite{i3DGS}, GaME~\cite{GaME}, and EmbodiedSplat, with rendering PSNR reported in parentheses.
Across these three backbones, higher rendering PSNR accompanies higher grounding accuracy.
These results indicate that OnQue can perform grounding under substantially lower rendering quality while benefiting from higher-quality Gaussian maps.

\section{Agent Prompts for OnQue}
\label{sec:supp_agent_prompts}
The prompts below are edited for readability from the ScanRefer implementation.
They preserve the agents' roles and decision rules.
At runtime, each prompt is assembled with the corresponding query, evidence, and response schema.
The pipeline handles keyframe-pose retrieval, on-demand view rendering, SAM3, Gaussian-region construction and refinement, and tool execution.

\section{Project Page}
\label{sec:offline_project_page}
Our project page (\url{https://cau-vilab.github.io/OnQue/}) provides a demonstration video, interactive framework, and results across the four benchmarks.
The page contains the following material.

\begin{itemize}
    \setlength{\itemsep}{3pt}
    \setlength{\parskip}{0pt}

    \item \textbf{Demonstration Video.}
    A video illustrating OnQue's streaming 3D visual grounding, with controls for playback, seeking, and fullscreen viewing.

    \item \textbf{Memory Design.}
    An introduction to the separation of Persistent Spatial Memory (PSM) from Transient Semantic Structure (TSS), explaining what OnQue retains across queries and what it constructs and releases for each query.
    
    \item \textbf{Method.}
    An interactive walkthrough of PSM, TSS (Q-Graph), the Node, Edge, and Review Agents, and Q-Release, with accompanying stage-specific videos.
    Readers can select individual stages, follow the automatic walkthrough, or enlarge the complete framework figure.

    \item \textbf{Qualitative Comparison.}
    A comparison video with dataset-specific navigation for ScanRefer, Multi3DRefer, ScanNet++, and SURPRISE3D.
    The accompanying \emph{Sequence efficiency} plots compare processing time, persistent storage, and full-sequence 3D mIoU for long and short observation sequences.

    \item \textbf{Quantitative Comparison.}
    Dataset tabs provide accuracy comparisons across the four datasets, with selectable bar charts for 3D mIoU and Acc@10 and tables reporting 3D mIoU, Acc@8, and Acc@10.

    \item \textbf{Computational Cost.}
    Comparisons of persistent storage, peak GPU memory usage, and processing time on the largest evaluated scenes in ScanRefer and ScanNet++.
    Dataset tabs provide cost summaries and the complete comparison tables.
\end{itemize}


\clearpage
\begingroup

\makeatletter
\setlength{\@fptop}{0pt}
\setlength{\@dblfptop}{0pt}
\setlength{\@fpbot}{0pt plus 1fil}
\setlength{\@dblfpbot}{0pt plus 1fil}
\makeatother

\begin{figure*}[p]
    \centering

    {\small\textbf{(A) ScanRefer}}\par\smallskip
    \includegraphics[
        page=1,
        width=0.9\textwidth
    ]{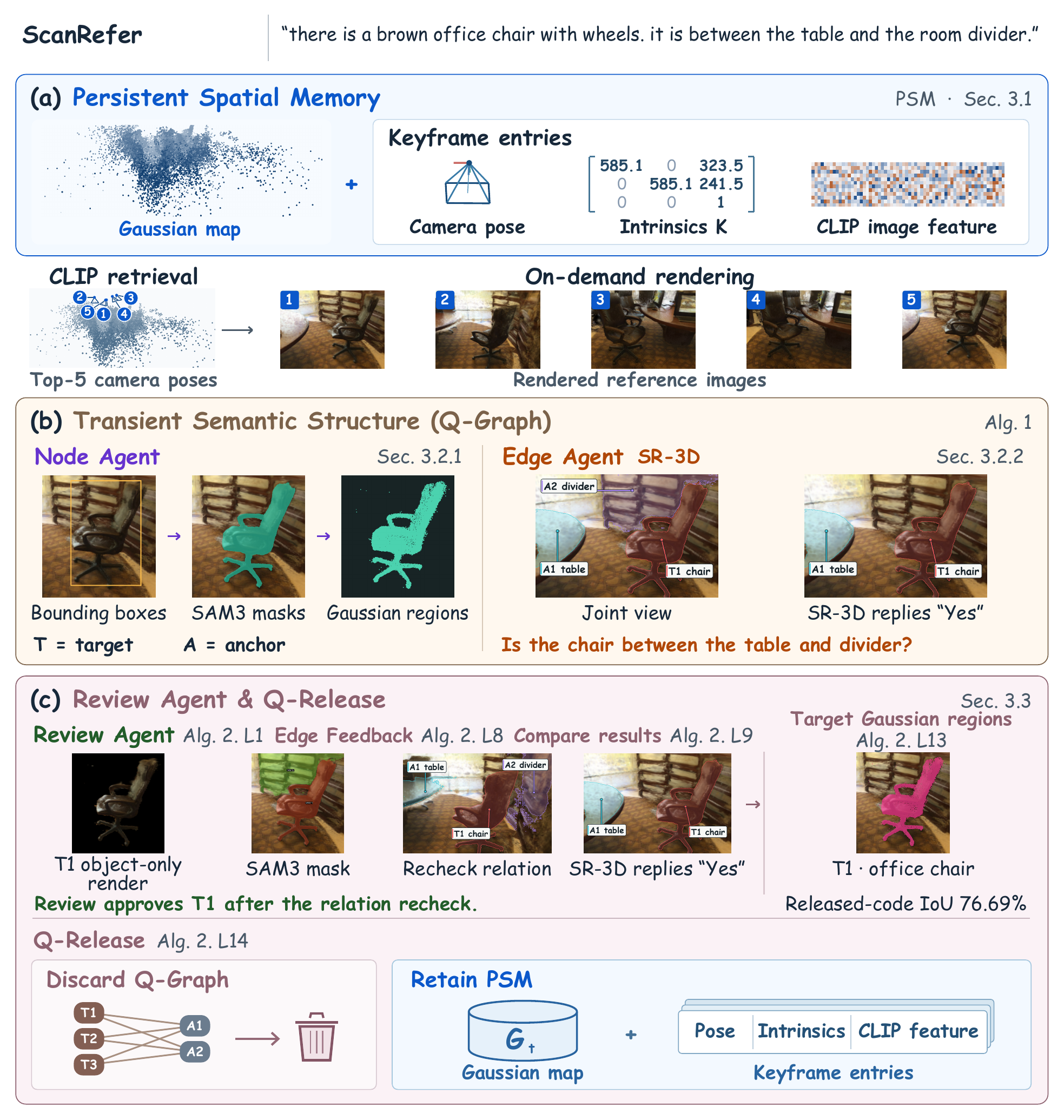}

    \caption{
    \textbf{Step-by-step grounding across four datasets.}
    Each example shows CLIP-based pose retrieval and on-demand view rendering from persistent spatial memory, Q-Graph construction, review, and Q-Release.
    \textbf{(A) ScanRefer:} Edge Feedback triggers a recheck of whether chair T1 is between the table and room divider.
    The Edge Agent reassesses the relation using SR-3D, after which the Review Agent approves T1.
    }
    \label{fig:supp_pipeline}
\end{figure*}
\clearpage

\begin{figure*}[p]
    \ContinuedFloat
    \centering

    {\small\textbf{(B) ScanNet++}}\par\smallskip
    \includegraphics[
        page=2,
        width=0.9\textwidth
    ]{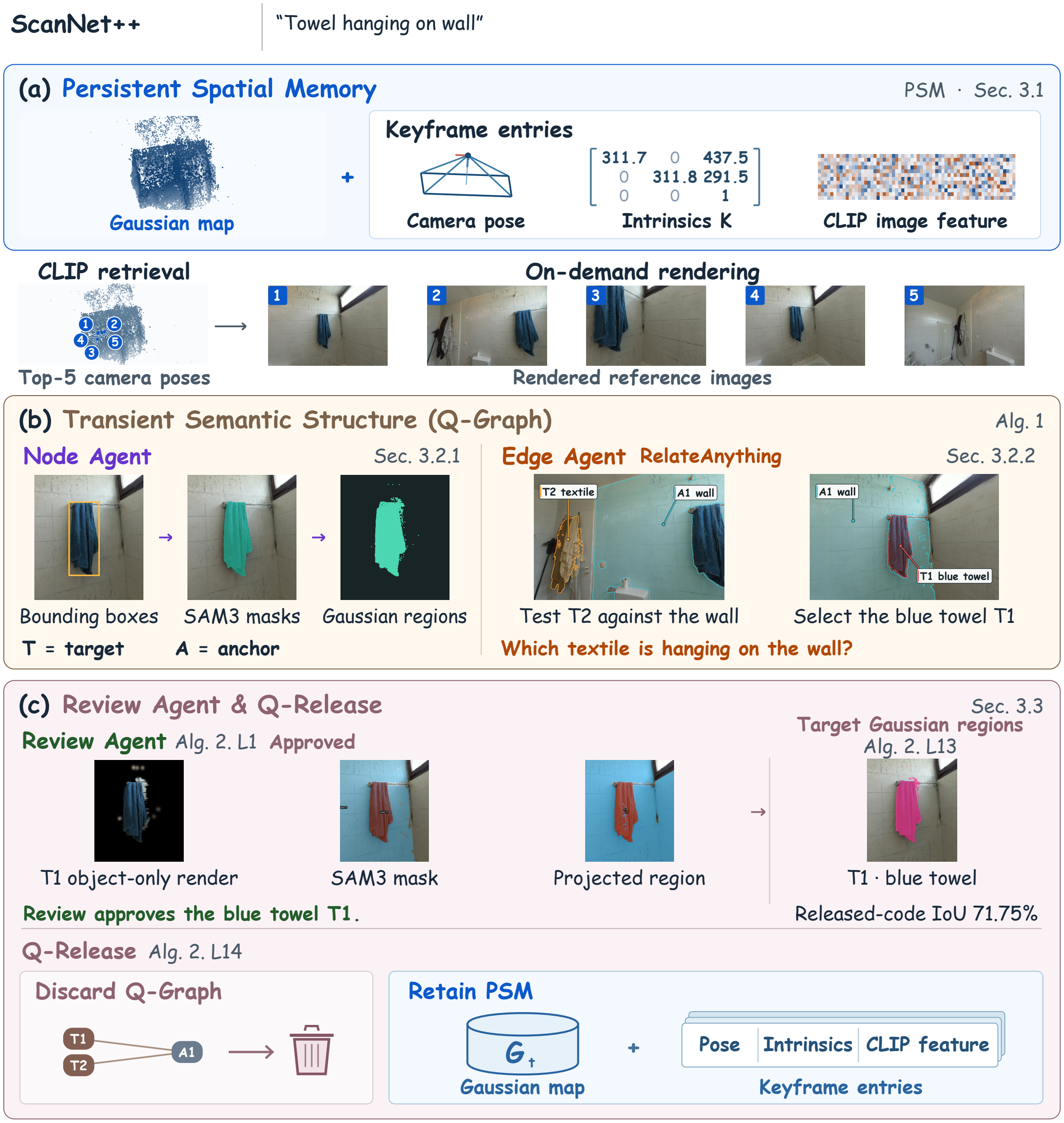}

    \caption[]{
    \textbf{Step-by-step grounding across four datasets (continued).}
    \textbf{(B) ScanNet++:} The Edge Agent uses RelateAnything to assess candidate T2 against the wall and selects the blue towel T1.
    The Review Agent checks T1's object-only render, SAM mask, and projected region before approving the selection.
    }
    \label{fig:supp_pipeline_scannetpp}
\end{figure*}
\clearpage

\begin{figure*}[p]
    \ContinuedFloat
    \centering

    {\small\textbf{(C) Multi3DRefer}}\par\smallskip
    \includegraphics[
        page=3,
        width=0.9\textwidth
    ]{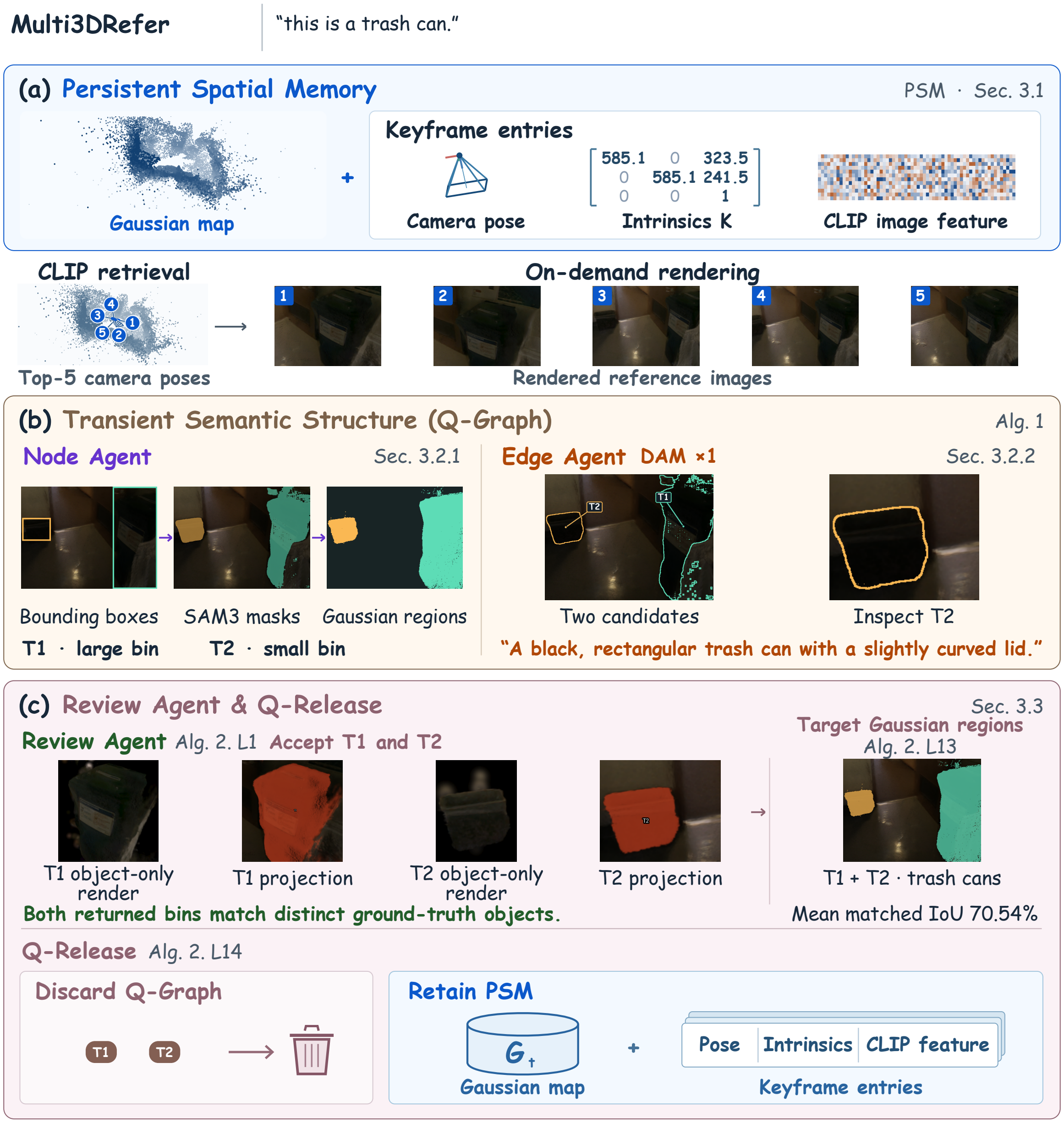}

    \caption[]{
    \textbf{Step-by-step grounding across four datasets (continued).}
    \textbf{(C) Multi3DRefer:} The Node Agent grounds two trash-can candidates, and the Edge Agent uses DAM to obtain an object description for the smaller candidate T2.
    The Review Agent checks the object-only renders and projected regions of T1 and T2 and accepts both as the final targets.
    }
    \label{fig:supp_pipeline_multi3drefer}
\end{figure*}
\clearpage

\begin{figure*}[p]
    \ContinuedFloat
    \centering

    {\small\textbf{(D) SURPRISE3D}}\par\smallskip
    \includegraphics[
        page=4,
        width=0.9\textwidth
    ]{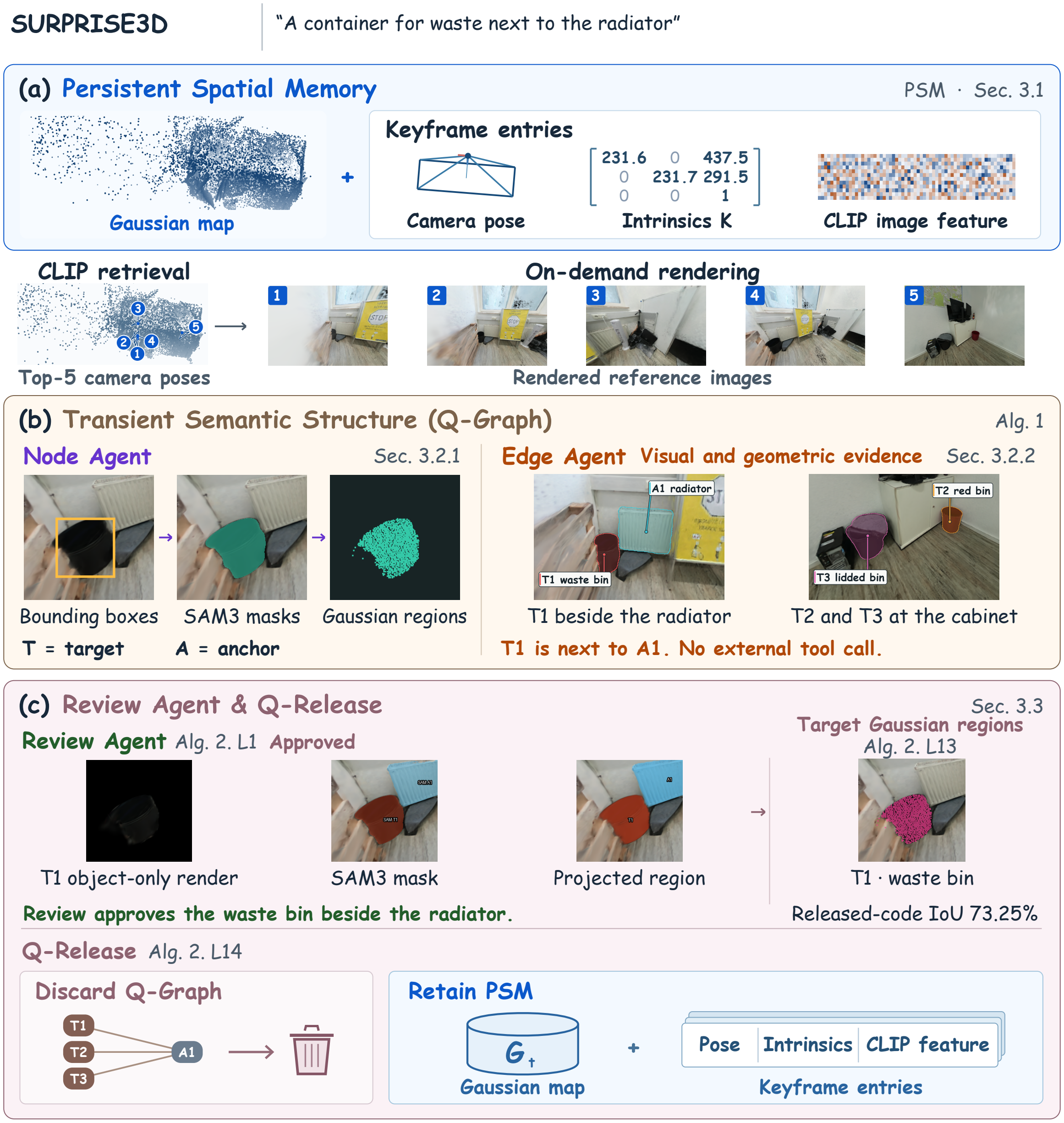}

    \caption[]{
    \textbf{Step-by-step grounding across four datasets (continued).}
    \textbf{(D) SURPRISE3D:} The Edge Agent uses visual and geometric evidence to distinguish waste bin T1 beside radiator A1 from candidates T2 and T3 near the cabinet.
    The Review Agent checks T1's object-only render, SAM mask, and projected region and approves T1 as the final target.
    }
    \label{fig:supp_pipeline_surprise3d}
\end{figure*}
\clearpage

\endgroup

\begingroup
\definecolor{OnQuePromptBlue}{HTML}{28568C}
\definecolor{OnQuePromptBackground}{HTML}{F5F7FA}

\providecommand{\OnQueAgentPageBreak}{}

\newtcolorbox{OnQueAppendixPromptBox}[1]{%
  enhanced,
  title={#1},
  fonttitle=\sffamily\bfseries\small,
  coltitle=white,
  colframe=OnQuePromptBlue,
  colback=OnQuePromptBackground,
  colbacktitle=OnQuePromptBlue,
  attach boxed title to top left={xshift=10pt,yshift=-\tcboxedtitleheight/2},
  boxed title style={boxrule=0pt,arc=1pt,left=5pt,right=5pt,top=2pt,bottom=2pt},
  boxrule=0.5pt,
  arc=3pt,
  boxsep=0pt,
  left=11pt,
  right=11pt,
  top=14pt,
  bottom=10pt,
  before skip=16pt,
  after skip=9pt,
  fontupper={\small\setlength{\parskip}{5pt}\setlength{\parindent}{0pt}},
}

\makeatletter
\if@twocolumn
  \newenvironment{OnQueAppendixPrompt}[1]
    {\begin{figure*}[tp]\begin{OnQueAppendixPromptBox}{#1}}
    {\end{OnQueAppendixPromptBox}\end{figure*}}
\else
  \newenvironment{OnQueAppendixPrompt}[1]
    {\begin{OnQueAppendixPromptBox}{#1}}
    {\end{OnQueAppendixPromptBox}}
\fi
\makeatother



\begin{OnQueAppendixPrompt}{Node Agent system prompt}
\textbf{Role.}
You are the Node Agent.
Read the original query and inspect the supplied reference images together.
Identify plausible objects for the requested Target and any direct Anchor.
For each role, record the object name, its own properties, and the query phrases that identify it.
Pass direct Target--Anchor relations and explicit ordering to the Edge Agent.
Keep an Anchor's secondary qualifiers as identification context.
For example, in ``the bed beside the cabinet to the right of the window,'' the bed is the Target, the cabinet is the direct Anchor, and ``beside'' is the relation for the Edge Agent.
For ``the chair between the door and the box,'' retain both Anchor endpoints.

\textbf{Localization.}
Give each distinct physical object a separate candidate ID and reuse that ID across reference images when correspondence is supported.
For each visible observation, output its view ID and one tight bounding box \mbox{\texttt{[left, top, right, bottom]}}, normalized to \texttt{[0, 1]} from the top-left corner.
Use the supplied candidate limit.
Record required but unseen objects without boxes.
Report explicit count or ordinal constraints separately from the number of plausible candidates.

\textbf{Feedback.}
When new reference images arrive, inspect them jointly with the retained images.
Use existing masks, Gaussian positions and extents, and camera projections where provided to associate new observations with existing objects.
For a requested box correction, inspect the supplied images together and accept, adjust, or reject the proposed box for the specified view.
State the visual evidence supporting the decision.

\textbf{Output.}
Return structured JSON with the query-linked object definitions, relation phrase, cardinality information, candidate IDs and observations, and missing roles.
The pipeline applies SAM3 using the returned bounding boxes.
\end{OnQueAppendixPrompt}

\OnQueAgentPageBreak



\begin{OnQueAppendixPrompt}{Edge Agent system prompt}
\textbf{Role.}
You are the Edge Agent.
Define the Target--Anchor relations or Target-only ordering requested by the original query.
Use the Node Agent's acquired objects and preserve their identities and masks.
Distinguish required joint endpoints from alternatives for the same Anchor.
For ``between,'' assess the joint configuration of the Target and both Anchors.
An ordinal may have no Anchor.
For a query with neither a relation nor an ordering, pass the Node Agent's selection through.

\textbf{Evidence.}
Inspect the reference images, linked SAM masks, and Gaussian measurements together.
Interpret each measurement in its stated camera or coordinate frame and check object visibility.
Distinguish supported claims, concrete contradictions, and relations that remain unobserved.
Compare candidates using the requested relation and keep a plausible selection provisional when the evidence is incomplete.

\textbf{Optional Tool.}
Use the supplied geometry first.
If a specific ambiguity could change the target selection, choose at most one specialist tool call in this Edge invocation.
Use RelateAnything for a visible relation between two SAM regions, DAM for the visible appearance of one object, or SR-3D for a spatial question requiring aligned depth or 3D evidence.
Use verified scene units for metric distances.
Treat the tool response as additional evidence and reconcile it with the reference images and geometric measurements.

\textbf{Output.}
Return structured JSON with relation definitions, relation and candidate-pair assessments, selected pair IDs when supported or provisional, and an optional tool request.
\end{OnQueAppendixPrompt}

\OnQueAgentPageBreak



\begin{OnQueAppendixPrompt}{Review Agent system prompt}
\textbf{Role.}
You are the Review Agent.
Read the original query, shared query record, previous feedback, and actual changes from earlier attempts.
Check the Node Agent's and Edge Agent's claims against the supplied evidence.
Inspect the reference images together with their SAM masks, full-scene and object-only Gaussian renders, and corresponding 3D positions or projections.
Compare the object-only renders with the SAM-marked reference images from the same camera poses to check whether the acquired Gaussian regions match the identified objects and parts.

\textbf{Decision.}
Assess the Target, any required Anchors, and the requested spatial relations.
Mark each requirement as satisfied, contradicted, or unobserved.
Approve an acquired Target when the required identities are established and the relation is satisfied or unnecessary.
If evidence is missing, specify what additional reference images must show.
Preserve a correctly identified object when the error concerns only its Gaussian-region extent.
If the policy permits retaining a candidate after an evidence-acquisition attempt, require established identities and an absence of current contradictions.
Report any remaining unobserved relations explicitly.

\textbf{Feedback.}
For an incorrect object interpretation, missing visible mask, or region-boundary error, request a correction from the Node Agent.
Identify the affected object or role, propose a normalized bounding box when a replacement or corrected region is visible, and explain the supporting visual evidence.
For an incorrect or omitted spatial relation, provide the Edge Agent with the affected relation, participating objects, and relevant evidence.
When object identity, extent, or spatial relations require further visual evidence, request additional reference images and specify the missing information.
Compatible requests may be issued together.
When an Anchor changes, reassess its relation to the current Target.

\textbf{Output.}
Return structured JSON with object and view checks, approval status, and concrete feedback requests.
Identify the supporting view, object, and measurement IDs.
\end{OnQueAppendixPrompt}



\begin{OnQueAppendixPrompt}{Same-object region comparison prompt}
Read the original correction request.
Compare the current and proposed Gaussian regions of the same physical object using the supplied reference images.
Use the corresponding full-scene images, SAM masks, object-only renders, and renders of added and removed Gaussians.
Identify recovered object parts, foreign regions removed or introduced, and genuine object parts lost.
Select the complete Gaussian-region version that better represents the same object.
Retain the current version when the evidence for improvement is uncertain.
Cite the images and regions supporting the selection.
\end{OnQueAppendixPrompt}

\begin{OnQueAppendixPrompt}{Final candidate comparison prompt}
Compare the current target selection with alternative grounded candidates, including newly acquired objects.
Evaluate each candidate against the original query using the corresponding reference images, SAM masks, and 3D geometric evidence.
An unobserved relation may remain uncertain when another candidate better satisfies the available evidence.
For a single-target query, select the best-supported candidate.
Select multiple targets only when each distinct object independently satisfies the query and the query permits multiple targets.
Return the selected candidate IDs, comparative evidence, and unresolved conditions.
\end{OnQueAppendixPrompt}

\endgroup


\end{document}